\documentclass{article} 
\usepackage{iclr2027_conference,times}

\usepackage{amsmath,amsfonts,bm}

\def\eqref#1{equation~\ref{#1}}

\def\1{\bm{1}}

\DeclareMathAlphabet{\mathsfit}{\encodingdefault}{\sfdefault}{m}{sl}
\SetMathAlphabet{\mathsfit}{bold}{\encodingdefault}{\sfdefault}{bx}{n}

\usepackage{hyperref}
\usepackage{url}
\hypersetup{hidelinks}
\usepackage{kotex}
\usepackage{todonotes}
\usepackage{graphicx}
\usepackage{booktabs}
\usepackage{multirow}
\usepackage{array}
\usepackage{pifont}

\usepackage{caption}

\usepackage{amsmath, amsthm}

\usepackage{algorithm}
\usepackage{float} 
\usepackage{amssymb}
\usepackage{algpseudocode}
\usepackage{amsmath}
\usepackage{makecell}
\usepackage{tabularx} 
\usepackage{wrapfig}
\usepackage{threeparttable}
\usepackage{graphicx}

\usepackage{pifont}

\usepackage{etoc}
\etocdepthtag.toc{mtchapter}
\etocsettagdepth{mtchapter}{subsubsection}
\etocsettagdepth{mtappendix}{none}

\usepackage{amsthm}

\usepackage{afterpage}

\title{SERESA: Selective Recurrence Restriction for State Space Duality Acceleration} 

\author{Byoungchan Ko$^1$\thanks{Equal Contribution}\hspace{6mm} Minseok Kang$^1$\footnotemark[1]\hspace{6mm} Keonyoung Lee$^1$\hspace{6mm}
Chanyoung Kim$^2$\hspace{6mm} \\ \textbf{Hyunwoo Kim$^1$\hspace{6mm} \thanks{Corresponding Authors}Dahuin Jung$^1\footnotemark[2]$}\\
$^1$Department of Artificial Intelligence, Chung-Ang University \\
$^2$School of Computer Science and Engineering, Soongsil University \\
}

\iclrfinalcopy 
\begin{document}

\maketitle
\vspace{-6mm}
\begin{abstract} \label{0abstract}

Mamba-2's State Space Duality (SSD) enables hardware-efficient chunk-wise recurrence, yet its computational efficiency does not translate proportionally into prefill latency. Despite accounting for less than 5\% of FLOPs, SSD consumes nearly 20\% of prefill latency, motivating us to examine temporal dependencies across SSD heads. While SSD applies full recurrence uniformly, 
\textcolor{black}{recurrent contributions to the SSD output vary substantially in temporal range across heads.}
We quantify this heterogeneity by defining the effective recurrence distribution and its expected lag, Effective Recurrence Length (ERL). Our ERL analysis reveals that most heads concentrate their contributions at short temporal lags, whereas long-range \textcolor{black}{recurrence is} confined to a small subset of heads. The head-wise ERL ordering also remains stable across input distributions, revealing a quasi-static recurrence structure. Building on this, we propose SERESA, a training-free framework that selectively restricts recurrence. SERESA determines the number of restricted heads from the ERL distribution and selects heads that retain the most contribution within a prescribed recurrence length. It reduces their intra- and inter-chunk computation while recovering boundary-crossing contributions through boundary correction, leaving full recurrence for the remaining heads. Without additional training or input-dependent reselection, SERESA restricts 78--83\% of heads across Mamba-2 and Nemotron-H while closely matching full-recurrence baseline perplexity and downstream accuracy. It accelerates the SSD core by $1.75$--$2.02\times$\textcolor{black}{, achieving} up to $1.29\times$ end-to-end prefill speedup with projection quantization \textcolor{black}{and $1.06$--$1.22\times$ on its own}. Code is available at \url{https://github.com/cau-hai-lab/SERESA.git}.

\end{abstract}

\section{Introduction}


Scaling sequence models to long contexts requires efficient sequence processing. Despite their strong modeling capacity, attention-based Transformers incur quadratic complexity with sequence length~\citep{vaswani2017attention}, making such scaling computationally expensive~\citep{dao2022flashattention}. Mamba reduces this complexity to linear through input-dependent state space recurrence~\citep{gu2024mamba}, while Mamba-2 recasts the recurrence as chunk-wise structured computation via State Space Duality (SSD)~\citep{dao2024transformers}. SSD evaluates intra-chunk recurrent contributions through matrix multiplication while propagating information across chunks via recurrent states, efficiently exploiting modern accelerators~\citep{dao2024transformers}. Mamba-3 further generalizes this recurrence through exponential-trapezoidal discretization while preserving the SSD formulation~\citep{lahoti2026mamba3}. Yet, SSD's hardware-efficient design does not fully translate into proportional latency savings during prefill. Our profiling reveals a striking disparity: SSD accounts for only 4.74\% of total FLOPs and 3.81\% of the memory footprint, yet consumes nearly 20\% of the total prefill latency. This discrepancy between computational cost and actual latency warrants a closer examination of SSD computation, suggesting substantial room for prefill optimization.



Prior work has explored SSD optimization along distinct computational dimensions. SSDi8 quantizes SSD activations to INT8, executing the original computation at lower precision~\citep{kim2026ssdi8}. 
While this reduces per-operation execution cost, it leaves the structure and volume of full SSD computation unchanged. Accordingly, our prefill evaluation shows only a $1.26$--$1.31\times$ SSD core speedup. GHOST, in contrast, applies structured pruning to the recurrent state dimension, reducing state-update cost~\citep{menezes2026ghost}. Pruning 50\% of the state dimensions yields a $1.50$--$1.66\times$ SSD core speedup, but reduces state capacity and increases perplexity by $3.6$--$13.0\%$ across the evaluated models and datasets. These results indicate substantial headroom for further reducing SSD inference latency beyond precision reduction and state pruning.

To explore an alternative optimization axis, we shift our focus to the head-wise recurrence structure of SSD layers. SSD partitions its hidden representation across multiple SSD heads, each with an independent recurrent state and head-specific transition dynamics~\citep{dao2024transformers}. Consequently, the dynamics governing the retention and decay of past information can vary substantially across heads. Yet, SSD applies full recurrence computation uniformly to all heads, irrespective of their contribution to the output. This motivates our central question: \textit{Does every SSD head require full recurrence to preserve model performance?}

We formalize this question through the effective recurrence distribution, which characterizes how \textcolor{black}{recurrent contributions to the SSD output} are distributed over temporal lags. Specifically, we aggregate and normalize the contribution of the value at position $j$ to the output at position $i$ through the recurrent path as a function of temporal lag $i-j$, thereby defining the effective recurrence distribution over temporal lags, whose expected lag we use as the Effective Recurrence Length (ERL). Our analysis reveals pronounced head-wise heterogeneity: most low-ERL heads concentrate their contributions at short temporal lags, whereas long-range recurrent contributions are concentrated in a small subset of high-ERL heads. This imbalance suggests that applying full recurrence uniformly across all heads may be unnecessary.


Motivated by this head-wise heterogeneity, we propose SERESA (SElective REcurrence restriction for State space duality Acceleration), a training-free framework for SSD prefill acceleration. SERESA determines the fraction of heads to restrict from the head-wise ERL distribution and identifies the restricted heads based on their contribution coverage within a prescribed recurrence length. For these heads, SERESA restricts recurrence to the prescribed length, eliminating SSD computation beyond this recurrence range while preserving full recurrence for the remaining heads. This head-wise restriction is directly incorporated into chunk-wise SSD computation to realize tangible latency reductions. Moreover, head-wise ERL ordering exhibits a quasi-static property that remains stable across input domains, allowing the head partition to be fixed throughout deployment without per-input restriction decisions or additional training.

Across Mamba2-1.3B, 2.7B, and 8B, SERESA restricts recurrence computation in approximately 79--83\% of all heads while maintaining performance comparable to the full-recurrence baseline, achieving up to $2\times$ SSD speedup. On the hybrid Nemotron-H-8B architecture, SERESA further achieves approximately $1.75\times$ SSD speedup, demonstrating its effectiveness across both model scales and hybrid architectures. 
By eliminating recurrence computation itself, SERESA operates along a complementary optimization axis distinct from quantization and state-dimension reduction. When combined with quantization, SERESA yields up to $1.29\times$ end-to-end prefill speedup. These results demonstrate that full recurrence is not uniformly required across SSD heads and that incorporating head-wise recurrence structure into the execution policy provides an effective approach to accelerating SSD prefill. Our main contributions are summarized as follows.

\vspace{-0.5em}
\begin{itemize}
    \vspace{-5pt}
    \setlength{\itemsep}{-3pt}
    \setlength{\topsep}{-3pt}
    \setlength{\parsep}{-3pt}
    {\item We introduce the effective recurrence distribution and its expected lag, Effective Recurrence Length (ERL), revealing pronounced yet quasi-static head-wise heterogeneity, with long-range contributions concentrated in a small subset of heads.
 }
    \item We propose SERESA, a training-free framework that introduces head-wise selective recurrence restriction as a new optimization axis for SSD acceleration, eliminating unnecessary recurrence computation while retaining full recurrence for long-range heads.
    
    \item We validate SERESA across model scales and a hybrid architecture, achieving up to $2\times$ SSD speedup on Mamba-2 and $1.75\times$ on Nemotron-H while largely preserving baseline performance without fine-tuning. Combined with quantization, SERESA further achieves $1.29\times$ end-to-end prefill speedup, demonstrating complementarity with quantization.
\end{itemize}
\vspace{-0.5em}
    
    

\section{Related Work}   \label{2relatedworks}
\vspace{-3pt}
\subsection{Mamba}
\vspace{-3pt}

Mamba introduces selective state space models (SSMs) by making conventional linear time-invariant SSM parameters input-dependent, enabling data-dependent state retention and updates with linear work via associative scan~\citep{gu2024mamba}. However, its scan-based recurrence is less amenable to GPU tensor cores optimized for matrix multiplication. Mamba-2 improves hardware efficiency by simplifying state transitions to a per-head scalar-times-identity form and introducing State Space Duality (SSD), which represents recurrence as a lower-triangular semiseparable matrix~\citep{dao2024transformers}. Through chunk-wise decomposition, SSD evaluates the same full recurrence in linear complexity while using intra-chunk matrix multiplications. Mamba-3 preserves this parallel SSD formulation while generalizing exponential-Euler discretization to a more expressive exponential-trapezoidal scheme~\citep{lahoti2026mamba3}. Further technical details on Mamba formulations are provided in Appendix~\ref{app:mamba_background}.

\subsection{State Space Duality Optimization}
\vspace{-3pt}

Prior work on SSD optimization has primarily focused on reducing numerical precision or the state dimension. SSDi8 applies activation-aware quantization to accelerate prefill by executing the full SSD computation at lower precision, while leaving the amount of computation unchanged~\citep{kim2026ssdi8}. GHOST structurally prunes the state dimension to reduce recurrent-state memory and computation, but may incur quality degradation due to reduced state capacity~\citep{menezes2026ghost}. 
However, both methods retain full recurrence for all heads and do not optimize recurrence length on a per-head basis. SERESA instead targets the recurrence-length axis, selectively eliminating unnecessary SSD prefill computation on a per-head basis while preserving both precision and state dimension. It therefore provides an optimization axis complementary to quantization and state-dimension pruning.





\subsection{Sparse Attention}
\vspace{-2pt}

Efficient Transformer attention reduces quadratic computation by restricting the query--key support. Existing methods construct this support using predefined~\citep{child2019generating}, head-wise~\citep{xiao2025duoattention}, or input-adaptive patterns~\citep{jiang2024minference}, thereby reducing the number of token pairs or blocks evaluated during attention. Unlike these attention methods, SERESA restricts the temporal extent of SSD recurrence rather than query--key support. It derives head-wise computation policies from each head’s effective recurrence distribution, which characterizes \textcolor{black}{recurrent contributions to the SSD output} across temporal lags. SERESA retains full recurrence for heads requiring
long-range contributions while restricting the remaining heads to a limited recurrence
length, converting head-wise recurrence heterogeneity into a length-restricted computation structure.

\section{Preliminaries: Head-Wise SSD Formulation and Chunk-Wise Decomposition}
\label{3preliminary}


For a sequence of length $L$, SSD head $h$ has input and output $X_h,Y_h\in\mathbb{R}^{L\times d}$ satisfying $Y_h=M_hX_h$, where $d$ is the head dimension. The same SSD matrix $M_h$, determined by the discretized SSM parameters, applies to all $d$ channels within the head. At sequence position $t\in\{1,\ldots,L\}$, the discrete decay factor $\bar A_{t,h}=\exp(A_h\Delta_{t,h})$ is determined by the head-specific transition parameter $A_h<0$ and input-dependent step size $\Delta_{t,h}$. Meanwhile, $B$ and $C$ are parameterized over $G$ groups and shared within each group. For the group $g(h)$ containing head $h$, the discretized $B$ is $\bar{B}_{t,h}=\Delta_{t,h}B_{t,g(h)}$, incorporating the head-specific step size.

The full recurrence of a single SSD head can be written as the following causal lower-triangular matrix transformation, where we omit the head index for clarity:
\begin{equation}
Y
=
MX
=
\begin{bmatrix}
C_1^\top \bar{B}_1
&
0
&
\cdots
&
0
\\
\bar{A}_{2}C_2^\top\bar{B}_1
&
C_2^\top\bar{B}_2
&
\cdots
&
0
\\
\vdots
&
\vdots
&
\ddots
&
\vdots
\\
\left(\prod_{k=2}^{L}\bar{A}_{k}\right)C_L^\top\bar{B}_1
&
\left(\prod_{k=3}^{L}\bar{A}_{k}\right)C_L^\top\bar{B}_2
&
\cdots
&
C_L^\top\bar{B}_L
\end{bmatrix}
\begin{bmatrix}
X_1\\
X_2\\
\vdots\\
X_L
\end{bmatrix}.
\label{eq:ssd_matrix}
\end{equation}
For $j \leq i$, $M_{i,j}X_j$ represents the contribution of the input at position $j$ to the output at position $i$ through the recurrent path. The decay product $\prod_{k=j+1}^{i}\bar{A}_k$ determines how much of the information written at position $j$ is retained as it propagates to position $i$. Consequently, $Y_i$ aggregates recurrent contributions $M_{i,j}X_j$ from all positions $j \leq i$, each associated with a temporal lag $i-j$.

\paragraph{Intra- and Inter-Chunk Computation.}
Rather than explicitly constructing $M_h$, SSD partitions the sequence into chunks of size $Q$~\citep{dao2024transformers}. Conceptually, $M_h^{\mathrm{intra}}$ retains the block-diagonal regions of $M_h$, while $M_h^{\mathrm{inter}}$ captures the off-diagonal regions corresponding to contributions from preceding chunks. Intra-chunk contributions are computed via independent matrix multiplications, whereas inter-chunk contributions are propagated across chunks through recurrent states. Defining $Y_h^{\mathrm{intra}}=M_h^{\mathrm{intra}}X_h$ and $Y_h^{\mathrm{inter}}=M_h^{\mathrm{inter}}X_h$, the SSD output is $Y_h=Y_h^{\mathrm{intra}}+Y_h^{\mathrm{inter}}$.

\section{Analysis of Effective Recurrence Length}
\label{sec:analysis_erl}

Mamba-2 applies full recurrence uniformly across SSD heads~\citep{dao2024transformers}. However, each head's decay factor $\bar{A}_{t,h}=\exp(A_h\Delta_{t,h})$ depends on a head-specific $A_h$ and an input-dependent $\Delta_{t,h}$, such that heads may differ in their retention of past information. We quantify this variation through each head's distribution of  \textcolor{black}{recurrent contributions to the SSD output} across temporal lags, jointly accounting for the decay, input $X_h$, and input-dependent $B$ and $C$. We find that long-range contributions are concentrated in a small subset of heads and that this structure remains stable across input domains.

\begin{figure}[t]
    \centering
    \begin{minipage}[t]{0.48\columnwidth}
        \centering
        \includegraphics[height=4.0cm,width=\linewidth,keepaspectratio]
        {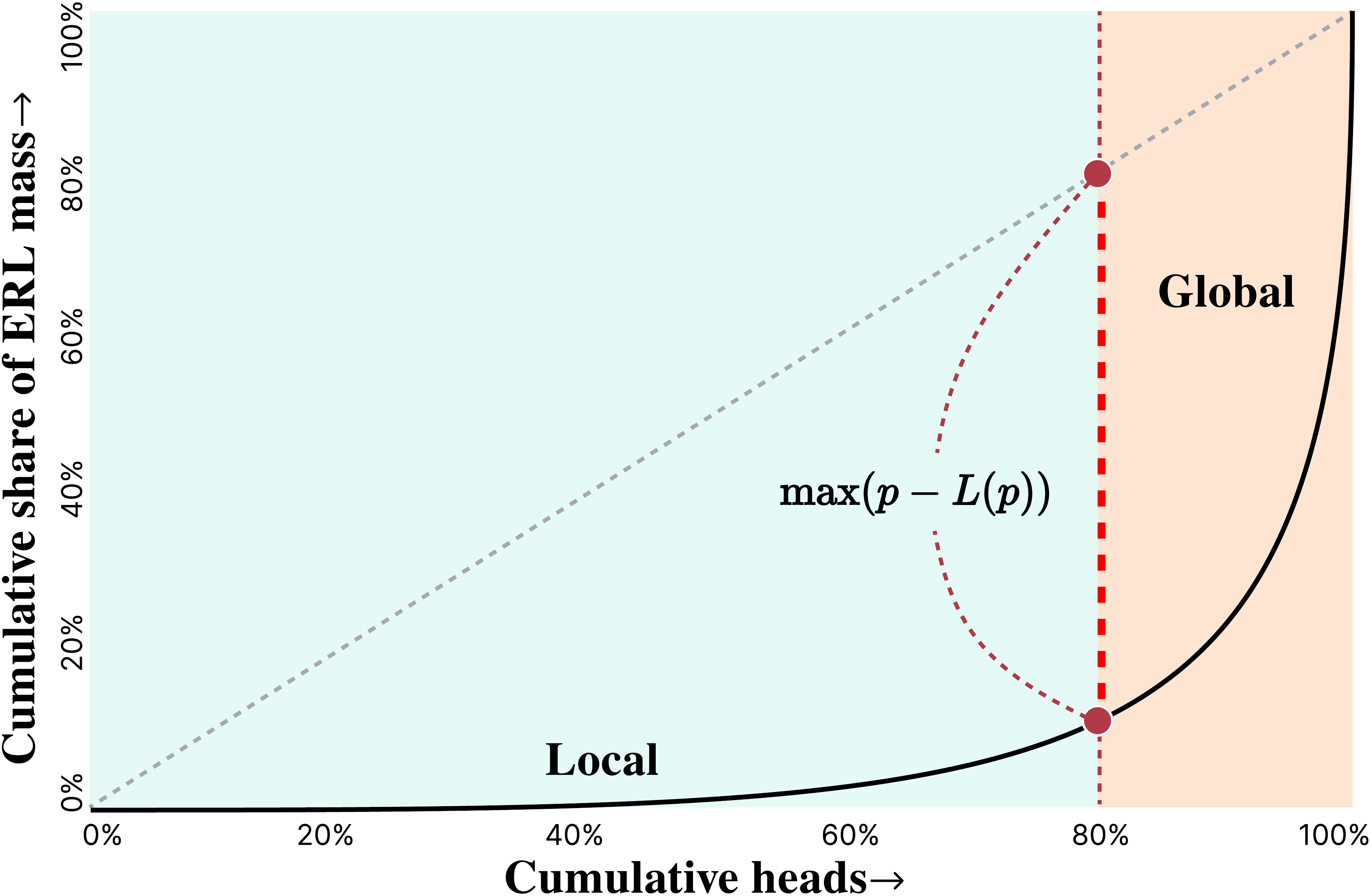}\par
        \vspace{-1mm}
        {\scriptsize (a)}
    \end{minipage}
    \hfill
    \begin{minipage}[t]{0.48\columnwidth}
        \centering
        \includegraphics[height=4.2cm,width=\linewidth,keepaspectratio]
        {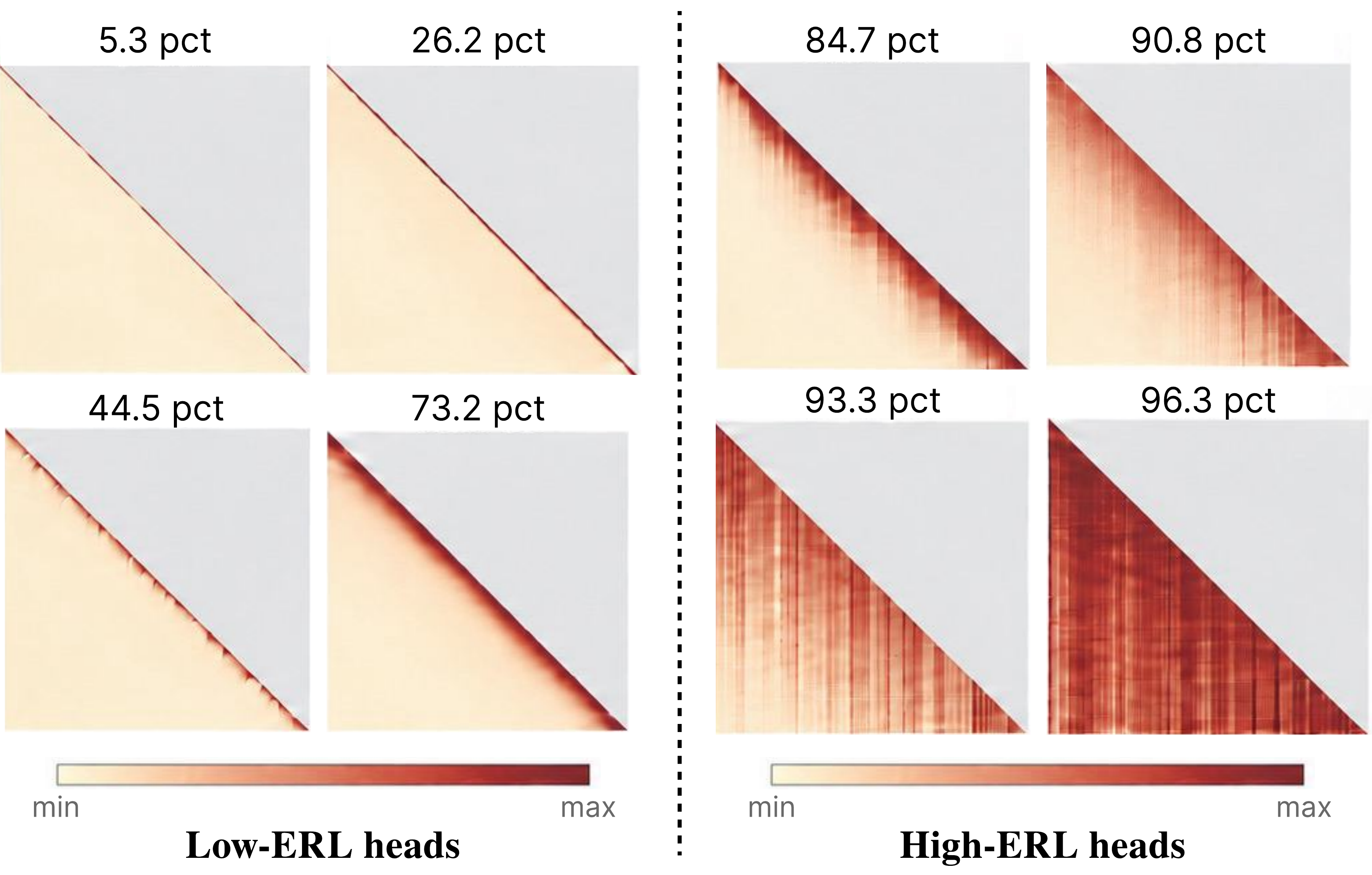}\par
        \vspace{-1mm}
        {\scriptsize (b)}
    \end{minipage}
    \vspace{-5pt}
    \caption{Head-wise effective recurrence structure in Mamba2-2.7B. (a) Cumulative ERL share $L(p)$ versus head share $p$; the maximizer of $p-L(p)$ determines the local-head budget. (b) Representative SSD matrices at different ERL percentiles, illustrating distinct temporal contribution patterns.}
    \label{fig:ERL}
\end{figure}
\subsection{Effective Recurrence Distribution}






The sequence length, number of heads, and head dimension are denoted by $L$, $H$, and $d$, respectively. Sequence positions are indexed by $i,j \in \{1,\dots,L\}$, and heads by $h \in \{1,\dots,H\}$. We first characterize how each head's \textcolor{black}{recurrent contributions to the SSD output} are distributed over temporal lags, and then use this distribution to quantify its effective recurrence length.

For head $h$, the recurrent contribution from position $j$ to output position $i$ depends on both the SSD coefficient $M_{i,j,h}$ and the source input $X_{j,h}$. We therefore define the pairwise recurrent contribution as
$c_h(i,j)=\left\|M_{i,j,h}X_{j,h}\right\|_2$, where
$M_{i,j,h}\in\mathbb{R}$ and $X_{j,h}\in\mathbb{R}^{d}$. We associate each contribution with its temporal lag $\ell=i-j$. By causality, only pairs with $j\leq i$ are valid, yielding $\ell\in\{0,\dots,L-1\}$. We aggregate contributions from all position pairs sharing the same lag:
\begin{equation}
m_h(\ell) = \sum_{i-j=\ell} c_h(i,j), \qquad \ell = 0, 1, \dots, L-1.
\end{equation}
Normalizing this contribution mass yields the effective recurrence distribution of head $h$:
\begin{equation}
p_h(\ell)
=
\frac{m_h(\ell)}
{\sum_{\ell=0}^{L-1} m_h(\ell)},
\qquad \ell=0,\dots,L-1,
\label{eq:lag_distribution}
\end{equation}
where $p_h(\ell)$ \textcolor{black}{is the per-head normalized fraction of recurrent contribution to the SSD output} at lag $\ell$. This distribution captures
the head's full temporal contribution profile. We summarize it by
its expected lag, Effective Recurrence Length (ERL):
\begin{equation}
\operatorname{ERL}(h)
=
\sum_{\ell=0}^{L-1} \ell p_h(\ell)
=
\frac{
\sum_{\ell=0}^{L-1} \ell m_h(\ell)
}{
\sum_{\ell=0}^{L-1} m_h(\ell)
}.
\label{eq:ERL}
\end{equation}
Thus, the effective recurrence distribution describes how contributions
are spread across lags, while ERL provides a scalar summary for
comparing their temporal range across heads.



\subsection{Quasi-Static Head-Wise Recurrence-Length Imbalance}
\label{sec:erl_imbalance}
\paragraph{Recurrence-Length Imbalance.} 
We first examine how effective recurrence is distributed across SSD heads to assess whether full recurrence is uniformly warranted. Figure~\ref{fig:ERL}(a) characterizes the head-wise ERL distribution of Mamba2-2.7B using a Lorenz curve, with heads ordered by increasing ERL. Its pronounced curvature indicates substantial ERL concentration among a small fraction of heads. Mamba2-2.7B yields a Gini coefficient of 0.834, with the top 10\% of heads accounting for 74.6\% of the total ERL; corresponding analyses are provided in Appendix~\ref{app:Head-Wise ERL Imbalance}. The recurrent contribution patterns further substantiate this heterogeneity. As shown in Figure~\ref{fig:ERL}(b), low-ERL heads exhibit contributions concentrated near the diagonal, indicating predominantly short-range recurrence. As ERL increases, the contribution mass extends toward longer temporal lags. These observations reveal a highly asymmetric recurrence structure: short-range recurrence dominates most heads, whereas long-range recurrence is concentrated in a small high-ERL subset.



\paragraph{Quasi-Static ERL Structure.}
We next examine whether this recurrence-length disparity reflects a persistent head-wise structure beyond input-dependent variation. We decompose log-ERL variation measured on WikiText-2~\citep{merity2016pointer}, CodeParrot~\citep{codeparrot}, GSM8K~\citep{cobbe2021training}, and ZH-Wiki~\citep{wikidump} into head, domain, and head$\times$domain interaction effects. As detailed in Appendix~\ref{app:quasi-static structure}, head differences account for 98.41\% of the total variation, compared with only 0.51\% for domain effects and 1.08\% for their interaction, indicating that domain-induced variation is minor relative to head-wise disparity. This head-dominant structure also persists in relative ordering: across all domain pairs, head-wise ERL in Mamba2-2.7B yields Spearman rank correlations of 0.9773--0.9912, with the ordering of low- and high-ERL heads largely preserved. Both the recurrence-length disparity and relative head hierarchy thus remain stable across input distributions.


\section{SERESA}
ERL is highly heterogeneous across SSD heads, while the head-wise ERL ordering remains stable across input distributions. SERESA exploits this quasi-static heterogeneity by partitioning SSD heads into local heads, which perform length-restricted recurrence that retains contributions within a prescribed length, and global heads, which preserve full SSD recurrence. This partition is incorporated into chunk-wise SSD computation to eliminate unnecessary recurrence computation while preserving the required boundary-crossing contributions.


\subsection{Distribution-Guided Recurrence Policy}

\paragraph{Recurrence Length Restriction.}
The cumulative decay in SSD suppresses recurrent contributions with increasing temporal lag, concentrating them within a limited range. Since the decay rate depends on head-specific parameters and input-dependent transitions, the effective recurrence span varies across heads. SERESA exploits this heterogeneity by restricting local heads to a recurrence length $R$, retaining contributions with $i-j<R$ and eliminating those with $i-j\ge R$. Global heads retain full SSD recurrence to preserve long-range contributions, with the resulting head partition fixed throughout inference.
\begin{figure*}[t]
    \centering
    \includegraphics[width=\textwidth]{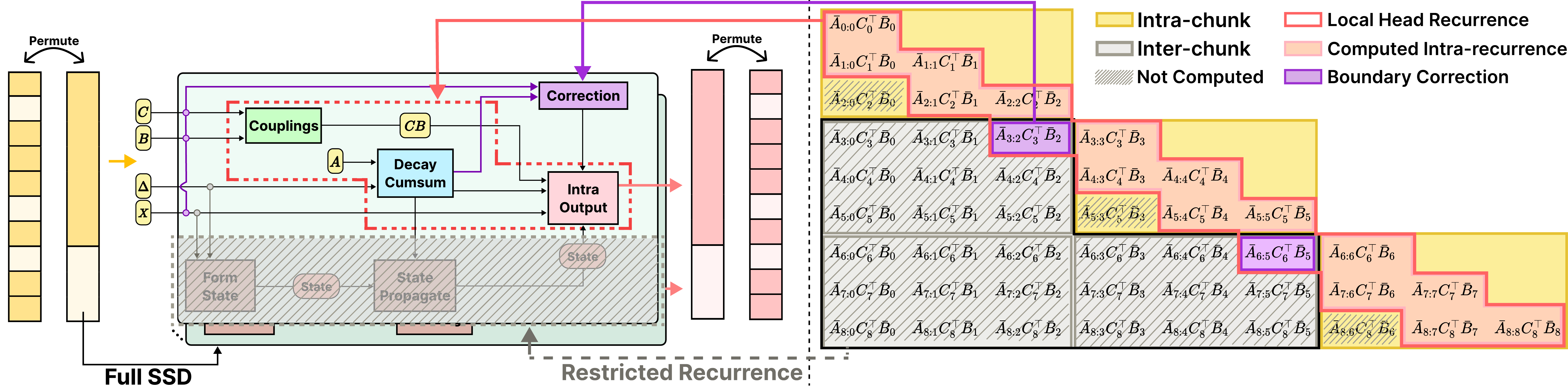}
    \caption{
    Overview of SERESA.
    Global heads retain the full SSD computation, whereas local heads omit the full inter-chunk recurrence and recover the required boundary-crossing contributions through boundary correction. The right panel shows the resulting length-restricted structure of the SSD matrix.
    }
    \label{fig:SERESA}
\end{figure*}
\paragraph{Local-Head Budget from ERL.}
ERL captures the overall temporal range of each head as the expected lag
under its effective recurrence distribution $p_h(\ell)$.
As shown in Section~\ref{sec:erl_imbalance}, its head-wise distribution is
strongly skewed: most heads have low ERL, whereas long-range recurrence is
concentrated in a small high-ERL subset. The Lorenz curve in Figure~\ref{fig:ERL}(a) ranks heads by ascending ERL and plots the cumulative ERL fraction $L(p)$ against the cumulative head fraction $p$. The gap $p-L(p)$ measures the disparity between a fraction of heads and its share of total ERL mass. Its maximum reflects both the prevalence of low-ERL heads and the concentration of ERL mass in the high-ERL tail, providing a distribution-derived reference for the local-head budget. Since the Lorenz-curve slope is
$L'(p)=\mathrm{ERL}(p)/\overline{\mathrm{ERL}}$, the maximum occurs where
$\mathrm{ERL}(p^\star)=\overline{\mathrm{ERL}}$.
SERESA therefore defines the local-head budget, i.e., the number of heads
subject to recurrence restriction, as
\begin{equation}
    K
    =
    \left|
    \left\{
    h \mid
    \mathrm{ERL}(h)<\overline{\mathrm{ERL}}
    \right\}
    \right|.
\end{equation}



\paragraph{Local-Head Selection by Coverage.}
The local-head budget $K$ determines only how many heads are subject to recurrence restriction. Which heads to restrict is determined by how much of each head's recurrent contribution is retained within the recurrence length $R$. We define the coverage of head $h$ as
\begin{equation}
    \textit{Coverage}_h(R)
    =
    \sum_{\ell<R} p_h(\ell).
\end{equation}
$\textit{Coverage}_h$ measures the fraction of recurrent contribution retained within lag $R$; higher coverage therefore implies less contribution loss under recurrence restriction.
The contribution beyond $R$ is $1-\textit{Coverage}_h(R)$, and ERL satisfies the tail-sum identity
\begin{equation}
\mathrm{ERL}(h)
= \sum_{\ell=0}^{L-1} \ell p_h(\ell)
= \sum_{R=1}^{L-1} \sum_{\ell=R}^{L-1} p_h(\ell)
= \sum_{R=1}^{L-1}
\left(1-\textit{Coverage}_h(R)\right).
\end{equation}
Thus, ERL aggregates contributions beyond all possible $R$, summarizing a head's overall temporal range, whereas $\textit{Coverage}_h$ quantifies the contribution retained at a specific $R$. Accordingly, ERL decides the local-head budget $K$, while $\textit{Coverage}_h$ selects the individual heads within that budget.
Given the full head set $\mathcal{H}$, SERESA selects the $K$ heads with the highest $\textit{Coverage}_h$:
\begin{equation}
    \mathcal H_{\mathrm{local}}
    =
    \underset{
        \mathcal S\subseteq\mathcal H,\,
        |\mathcal S|=K
    }{\arg\max}
    \sum_{h\in\mathcal S}
    \textit{Coverage}_h(R).
\end{equation}
This selection maximizes the recurrent contribution retained under length restriction, subject to the ERL-derived local-head budget. The head-partitioning algorithm is provided in
Appendix~\ref{app:head_partitioning}.

\subsection{Efficient Computation of Length-Restricted SSD Recurrence}
SERESA realizes the recurrence restriction policy directly within SSD's intra- and inter-chunk computation, eliminating computation for recurrent contributions with temporal lag $i-j\ge R$ in local heads. Figure~\ref{fig:SERESA} illustrates the overall computation flow and the corresponding SSD matrix structure. SERESA permutes heads according to the local/global partition, processes the two groups through distinct computation paths, and restores the original head ordering via inverse permutation.
\paragraph{Inter-Chunk Recurrence Restriction.}
$\textit{Coverage}_h$ of local heads rapidly saturates with $R$, reaching $99.58\%$ on average at $R=Q$, where $Q$ denotes the chunk size, as analyzed in Appendix~\ref{app:coverage_saturation}. This indicates negligible recurrent contributions beyond $R$. SERESA therefore imposes the length-$R$ restriction directly on inter-chunk computation. Global heads construct recurrent states from each chunk and propagate them across subsequent chunks, realizing full recurrence over $M_h^{\mathrm{inter}}$, which captures contributions across chunks. Local heads, however, require only contributions with $i-j<R$. SERESA bypasses their full inter-chunk recurrence, eliminating operations for $i-j\ge R$. Consequently, the K local heads require neither inter-chunk recurrent states nor recurrence across inter-chunk states, thereby reducing computation. This removal eliminates the entire $M_h^{\mathrm{inter}}$, shown as the gray region in Figure~\ref{fig:SERESA}. However, this region also contains boundary-crossing contributions within $R$, highlighted in purple. These contributions must therefore be preserved even when $i$ and $j$ reside in different chunks.

\paragraph{Boundary Correction.}
As illustrated in Figure~\ref{fig:SERESA}, SERESA separately restores the removed boundary-crossing contributions through boundary correction. For adjacent chunks of length $Q$, the temporal lag between two positions is $Q+i-j$, and only contributions satisfying $Q+i-j<R$ are restored. When $R\le Q$, these contributions are confined to a triangular region spanning the end of the preceding chunk and the beginning of the current chunk. SERESA constructs this boundary-correction block using the precomputed cumulative decay, $B$, and $C$, and adds it to the local-head output via batched matrix multiplication. This restores the required cross-chunk contributions within recurrence length $R$ without reinstating full inter-chunk recurrence.

\paragraph{Length-Restricted Intra-Chunk Computation.}
Removing inter-chunk recurrence alone leaves the full causal block of $M_h^{\mathrm{intra}}$ computed within each chunk size $Q$. Since \textcolor{black}{the contributions of local heads to the SSD output} are concentrated at shorter temporal lags, SERESA further restricts intra-chunk computation to entries satisfying $i-j<R$. Each local-head output thus receives intra-chunk contributions only from the current and preceding $R-1$ positions. Consequently, local heads require only length-restricted intra-chunk computation and boundary correction. \textcolor{black}{The length-restricted SSD forward algorithm is provided in Appendix~\ref{app:restricted_ssd}.}

\section{Experiments} \label{5exp}
\vspace{-3pt}

\begin{table}[t]
\centering
\small
\caption{Perplexity and SSD core latency across models. Config indicates bit precision for SSDi8, state-dimension pruning for GHOST, and local-head ratio for SERESA; speedup is measured relative to the corresponding baseline. See Appendix~\ref{app:additional_results} for GHOST at 25\% pruning.}
\setlength{\tabcolsep}{3.0pt}
\renewcommand{\arraystretch}{0.89}

\begin{tabular*}{\linewidth}{@{}c@{\extracolsep{\fill}}lcccccc@{}}
\toprule

\multirow{2}{*}[-3pt]{Model}
& \multicolumn{1}{@{}c}{\multirow{2}{*}[-3pt]{Method}}
& \multirow{2}{*}[-3pt]{Config.}
& \multicolumn{3}{c}{Perplexity}
& \multicolumn{2}{c}{Speed} \\
\cmidrule(lr){4-6}
\cmidrule(lr){7-8}

& &
& Pile
& WikiText-2
& C4
& SSD (ms)
& Speedup \\
\midrule

\multirow{4}{*}{Mamba2-1.3B}
& Baseline
& --
& 6.99 & 10.42 & 14.78
& 7.47 & 1.00$\times$ \\

& SSDi8
& 8-bit
& 7.04 & 10.55 & 14.89
& 5.86 & 1.27$\times$ \\

& GHOST
& $N$ (50\%)
& 7.25 & 11.77 & 15.71
& 4.81 & 1.55$\times$ \\

& SERESA (ours)
& 83.19\%
& \textbf{7.01}
& \textbf{10.43}
& \textbf{14.80}
& \textbf{3.70}
& \textbf{2.02$\times$} \\

\midrule

\multirow{4}{*}{Mamba2-2.7B}
& Baseline
& --
& 6.28 & 9.06 & 13.26
& 9.37 & 1.00$\times$ \\

& SSDi8
& 8-bit
& 6.30 & 9.13 & 13.32
& 7.17 & 1.31$\times$ \\

& GHOST
& $N$ (50\%)
& 6.61 & 10.11 & 13.74
& 6.25 & 1.50$\times$ \\

& SERESA (ours)
& 81.25\%
& \textbf{6.29}
& \textbf{9.07}
& \textbf{13.27}
& \textbf{4.76}
& \textbf{1.97$\times$} \\

\midrule

\multirow{4}{*}{Mamba2-8B}
& Baseline
& --
& 5.99 & 7.25 & 9.96
& 15.76 & 1.00$\times$ \\

& SSDi8
& 8-bit
& 6.06 & 7.41 & 10.08
& 12.33 & 1.28$\times$ \\

& GHOST
& $N$ (50\%)
& 6.58 & 7.90 & 10.81
& 9.50 & 1.66$\times$ \\

& SERESA (ours)
& 79.49\%
& \textbf{6.01}
& \textbf{7.26}
& \textbf{9.98}
& \textbf{8.85}
& \textbf{1.78$\times$} \\

\midrule

\multirow{4}{*}{Nemotron-H-8B}
& Baseline
& --
& 7.59 & 8.43 & 13.57
& 15.34 & 1.00$\times$ \\

& SSDi8
& 8-bit
& 7.83 & 8.72 & 14.09
& 12.17 & 1.26$\times$ \\

& GHOST
& $N$ (50\%)
& 8.56 & 9.30 & 14.98
& 9.57 & 1.60$\times$ \\

& SERESA (ours)
& 78.38\%
& \textbf{7.59}
& \textbf{8.36}
& \textbf{13.54}
& \textbf{8.77}
& \textbf{1.75$\times$} \\

\bottomrule
\end{tabular*}

\label{tab:ssd_performance}
\vspace{-5pt}
\end{table}

In the main experiments, we evaluate SERESA on Mamba2-1.3B, Mamba2-2.7B, Mamba2-8B~\citep{waleffe2024empirical}, and Nemotron-H-8B~\citep{nvidia2025nemotronh}, using $R=64$ by default. For each model, local-head ratio and $\textit{Coverage}_h$ are averaged over five length-$2{,}048$ Pile~\citep{gao2020pile} calibration sequences to determine a fixed head partition. This yields local-head ratios of 83.19\%, 81.25\%, 79.49\%, and 78.38\%, respectively. We evaluate perplexity on Pile, WikiText-2~\citep{merity2016pointer}, and C4~\citep{raffel2020exploring}, along with downstream accuracy. We compare against full SSD, SSDi8~\citep{kim2026ssdi8} with its 8-bit kernel, and GHOST~\citep{menezes2026ghost} with the state dimension pruned from $N=128$ to $N=64$. Ablations use Mamba2-2.7B unless noted otherwise. The main experiments use an NVIDIA A5000 at batch size 16 and sequence length $2{,}048$, with results averaged over 50 runs after 15 warm-ups. Implementation details are provided in Appendix~\ref{app:latency_setup}; calibration-set-size sensitivity is examined in
Appendix~\ref{app:calibration_stability}.


\subsection{Language Modeling Performance and SSD Acceleration}
\begin{wraptable}[15]{r}{0.42\textwidth}
\vspace{-1.21\baselineskip}
\centering
\caption{
Accuracy (\%) on WikiHop, Hyperpartisan, and ContractNLI for baseline and SERESA (ours).
}
\vspace{-.52\baselineskip}
\scriptsize
\setlength{\tabcolsep}{2.0pt}
\renewcommand{\arraystretch}{1.0}

\begin{tabular*}{\linewidth}{
    @{}l@{\extracolsep{\fill}}lcc@{}
}
\toprule
\multicolumn{1}{@{}c}{Task}
& \multicolumn{1}{@{}c}{Model}
& Baseline
& \makecell{SERESA} \\
\midrule

\multirow{4}{*}{WikiHop}
& Mamba2-1.3B & 25.3\% & 25.0\% \\
& Mamba2-2.7B & 27.3\% & 27.0\% \\
& Mamba2-8B & 36.0\% & 35.0\% \\
& Nemotron-H-8B & 43.3\% & 43.0\% \\

\midrule

\multirow{4}{*}{Hyperpartisan}
& Mamba2-1.3B & 63.5\% & 62.8\% \\
& Mamba2-2.7B & 63.8\% & 63.8\% \\
& Mamba2-8B & 45.3\% & 45.8\% \\
& Nemotron-H-8B & 74.3\% & 73.3\% \\

\midrule

\multirow{4}{*}{ContractNLI}
& Mamba2-1.3B & 13.0\% & 13.3\% \\
& Mamba2-2.7B & 17.3\% & 16.8\% \\
& Mamba2-8B & 48.8\% & 48.8\% \\
& Nemotron-H-8B & 28.5\% & 30.3\% \\

\bottomrule
\end{tabular*}
\label{tab:downstream}
\vspace{-1\baselineskip}
\end{wraptable}

We report language-modeling perplexity and SSD core speedup across four models in Table~\ref{tab:ssd_performance}. SERESA restricts recurrence in 78--83\% of SSD heads while maintaining perplexity close to the baseline on Pile, WikiText-2, and C4. It achieves SSD core speedups of $2.02\times$, $1.97\times$, $1.78\times$, and $1.75\times$ on Mamba2-1.3B, Mamba2-2.7B, Mamba2-8B, and Nemotron-H-8B, respectively, outperforming both SSDi8 with INT8 execution and GHOST with 50\% state-dimension pruning. Mamba-3 shows a similar trend with Mamba-2, with results and ERL analysis in Appendix~\ref{app:mamba3}.


We evaluate downstream accuracy on WikiHop~\citep{welbl2018constructing}, Hyperpartisan~\citep{kiesel2019semeval}, and ContractNLI~\citep{koreeda2021contractnli}.
Table~\ref{tab:downstream} shows that absolute accuracy differences from the baseline remain within 1.8 percentage points across 12 model--task pairs. The largest decrease is 1.0 point for Mamba2-8B on WikiHop and Nemotron-H-8B on Hyperpartisan, while several pairs match or exceed the baseline. SERESA also maintains long-context performance, as shown in Appendix~\ref{app:long_context}. 





\subsection{Combination with Existing Compression Methods}
\begin{wrapfigure}{r}{0.42\textwidth}
  \vspace{-1.0\baselineskip}
  \centering
  \includegraphics[width=0.40\textwidth]{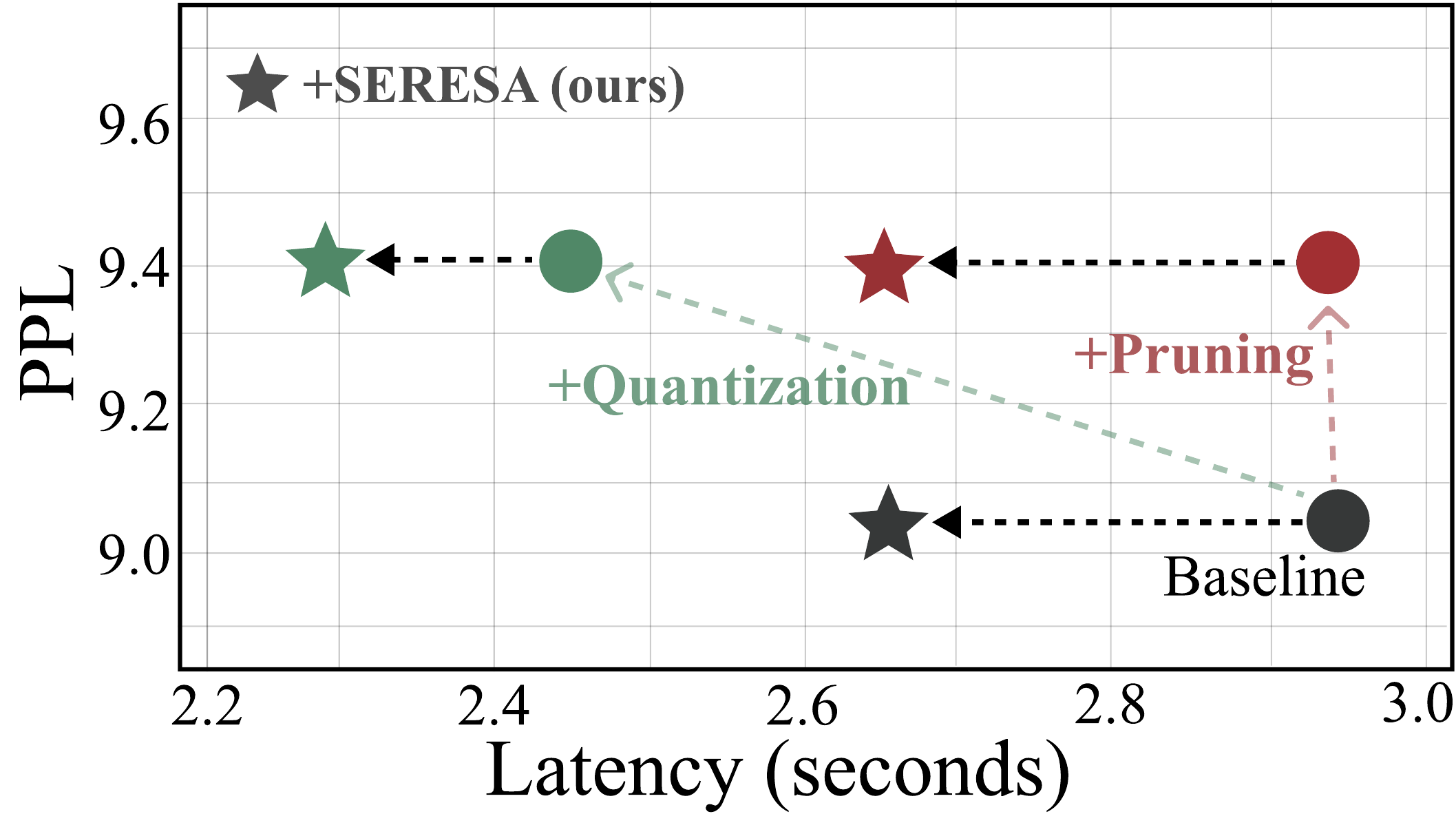}
  \vspace{-0.5\baselineskip}
  \caption{Combining SERESA with projection optimizations.}
  \label{fig:E2E_latency}
  \vspace{-1.0\baselineskip}
\end{wrapfigure} 

We evaluate SERESA with optimizations outside the SSD core in Figure~\ref{fig:E2E_latency}. Quamba2-based quantization~\citep{chiang2025quamba2} quantizes the input and output projections and RMSNorm, while SparseGPT~\citep{frantar2023sparsegpt} prunes the projections. As pruning uses no sparse kernel, we assess additional quality loss rather than direct latency reduction. On Mamba2-2.7B, SERESA achieves approximately $2\times$ SSD core and $1.1\times$ end-to-end speedups with negligible PPL degradation, consistent with Amdahl's law~\citep{amdahl1967validity}. Adding SERESA to quantization raises end-to-end speedup from $1.202\times$ to $1.287\times$, while the relative WikiText-2 PPL increase changes only from $3.80\%$ to $3.86\%$; with pruning, it remains approximately $3.64\%$. Thus, SERESA complements quantization and projection pruning while incurring minimal additional quality degradation.



\subsection{Ablation Study}
\label{sec:ablation}

\begin{wraptable}{r}{0.42\textwidth}
\vspace{-1.\baselineskip}
\centering
\caption{Perplexity increase (\%) over the baseline across calibration–test pairs.}
\vspace{-.52\baselineskip}
\scriptsize
\setlength{\tabcolsep}{1.0pt}
\renewcommand{\arraystretch}{0.95}

\begin{tabular*}{\linewidth}{@{}l@{\extracolsep{\fill}}cccc@{}}
\toprule
\multicolumn{1}{@{}c}{\multirow{2}{*}[-0.5ex]{\makecell{Calibration\\Dataset}}}
& \multicolumn{4}{c}{Test Dataset} \\
\cmidrule(l){2-5}
& Pile & CodeParrot & GSM8K & ZH-Wiki \\
\midrule
Pile       & 0.1\% & 0.3\% & 0.1\% & 0.2\% \\
CodeParrot & 0.0\% & 0.2\% & 0.1\% & 0.2\% \\
GSM8K      & 0.1\% & 0.2\% & 0.1\% & 0.2\% \\
ZH-Wiki    & 0.0\% & 0.2\% & 0.0\% & 0.2\% \\
\bottomrule
\end{tabular*}
\label{tab:calib_deploy}
\vspace{-2\baselineskip}
\end{wraptable}
\paragraph{Robustness to Calibration Distribution.}
We assess sensitivity to the calibration distribution in
Table~\ref{tab:calib_deploy}.
For each dataset, we determine a head partition and evaluate it on the same
and other datasets.
Relative PPL changes remain within $0.0\%$--$0.3\%$ across all
calibration--deployment pairs, including cross-dataset settings.
This result is consistent with the quasi-static head-wise recurrence
structure and indicates limited sensitivity to the calibration dataset.
\vspace{-1.5pt}
\begin{figure}[t]
    \centering
    \begin{minipage}[t]{0.53\columnwidth}
        \centering
        \includegraphics[height=4.2cm,width=\linewidth,keepaspectratio]
        {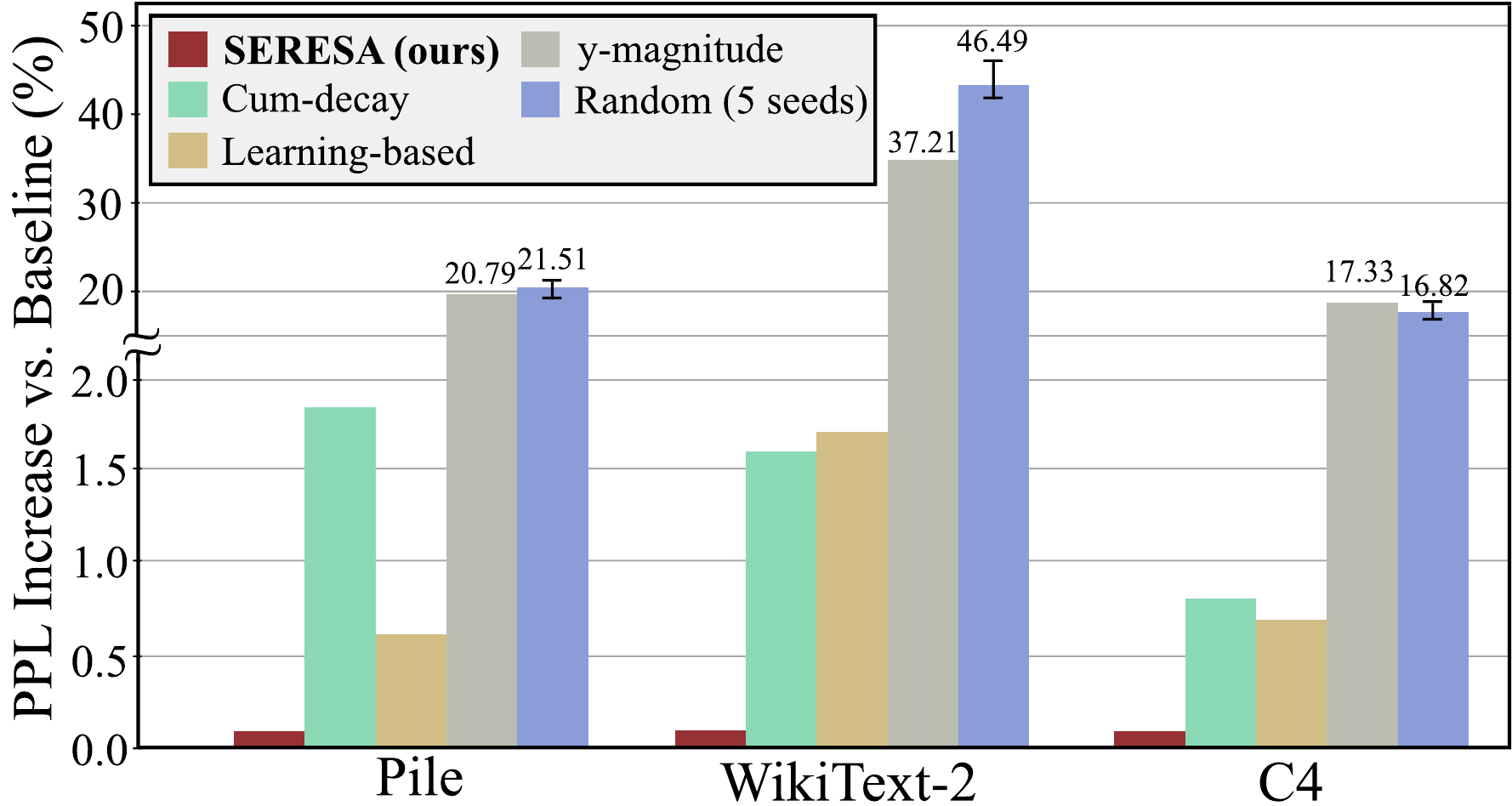}
        \vspace{-2mm}
        {\scriptsize (a)}
    \end{minipage}
    \hfill
    \begin{minipage}[t]{0.43\columnwidth}
        \centering
        \includegraphics[height=4.2cm,width=\linewidth,keepaspectratio]
        {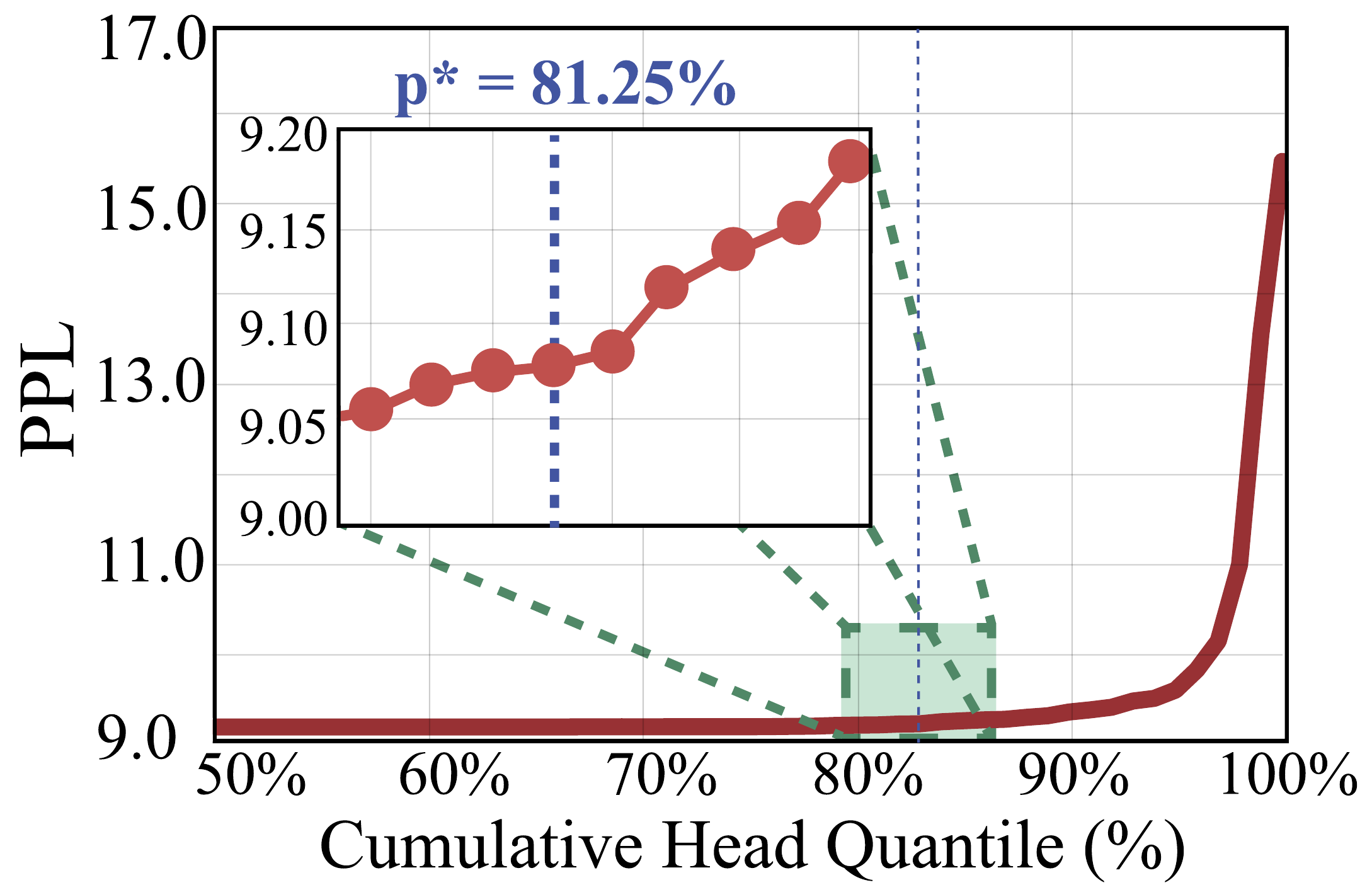}
        \vspace{-2mm}
        {\scriptsize (b) }
    \end{minipage}
    \caption{Ablations on Mamba2-2.7B. (a) Perplexity increase over baseline by head-selection criterion. (b) WikiText-2 perplexity versus local-head ratio; \(p^\star=81.25\%\) is selected by mean ERL.}
    \vspace{-6pt}
    \label{fig:ablation}
\end{figure}

\paragraph{Head-Selection Criterion.}
We compare head-selection criteria while fixing the local-head ratio at
$81.25\%$ and $R=64$, with exact boundary correction applied throughout.
\textcolor{black}{The alternatives are LongMamba-inspired input-dependent cumulative decay (cum-decay)~\citep{ye2025longmamba}}, the learning-based criterion of
DuoAttention~\citep{xiao2025duoattention}, $y$-magnitude, and random
selection.
In Figure~\ref{fig:ablation}(a), SERESA yields the smallest relative PPL
increases over the baseline: $0.26\%$, $0.12\%$, and $0.08\%$ on
Pile, WikiText-2, and C4.
\textcolor{black}{The corresponding increases are $1.89\%$, $1.58\%$, and $0.79\%$ for cum-decay}, and $0.61\%$, $1.65\%$, and $0.60\%$ for
learning-based selection.
These results show that jointly accounting for  \textcolor{black}{recurrent contribution to the SSD output} and temporal lag improves head selection for recurrence restriction.
\vspace{-1.5pt}
\paragraph{Local-Head Budget.}
\textcolor{black}{%
We vary the local-head ratio while keeping the recurrence length fixed at
$R=64$.
As shown in Figure~\ref{fig:ablation}(b), the mean-ERL threshold selects a local-head ratio of
$81.25\%$, at which WikiText-2 perplexity is $9.07$, compared with $9.06$ for
the baseline.
Perplexity increases gradually beyond this point and rises sharply as the
ratio approaches $100\%$.
A similar sweep on Mamba3-SISO-1.5B is provided in
Table~\ref{tab:mamba3_budget_sweep} of Appendix~\ref{app:mamba3}.
}

\vspace{-1.5pt}

\begin{wraptable}{r}{0.33\textwidth}
\vspace{-1.22\baselineskip}
\centering
\caption{
Perplexity and SSD core speedup as SERESA components are added sequentially.}
\vspace{-0.52\baselineskip}
\scriptsize
\setlength{\tabcolsep}{4.0pt}
\renewcommand{\arraystretch}{0.92}

\begin{tabular}{lcc}
\toprule
Config.
& Perplexity
& SSD$\times$ \\
\midrule

Baseline
& 9.06
& 1.00$\times$ \\

+ Inter skip
& 9.19
& 1.91$\times$ \\

+ Intra restriction
& 9.20
& 2.16$\times$ \\

+ Boundary correction
& \textbf{9.07}
& \textbf{1.97$\times$} \\

\bottomrule
\end{tabular}%

\label{tab:implementation_ablation}

\vspace{-1.5\baselineskip}
\end{wraptable}

\paragraph{Component Ablation.}
We evaluate SERESA's components in Table~\ref{tab:implementation_ablation}. Removing full inter-chunk recurrence yields a perplexity of 9.19 and a
$1.91\times$ SSD speedup.
Adding intra-chunk restriction raises speedup to $2.16\times$, with
perplexity at 9.20.
Exact boundary correction reduces perplexity to 9.07 while retaining a
$1.97\times$ speedup.
Thus, inter- and intra-chunk restrictions provide the main computational
savings, while boundary correction recovers most of the quality loss.
\vspace{-1.5pt}










\begin{wraptable}{r}{0.268\textwidth}
\vspace{-1.15\baselineskip}
\centering

\caption{
Perplexity and SSD core speedup across recurrence lengths.
}
\vspace{-3pt}
\vspace{-0.52\baselineskip}
\scriptsize
\setlength{\tabcolsep}{4.0pt}
\renewcommand{\arraystretch}{0.85}

\begin{tabular*}{\linewidth}{
    @{\extracolsep{\fill}}
    ccc
    @{}
}
\toprule
Restriction
& Perplexity
& SSD$\times$ \\
\midrule

16  & 9.36 & 2.52$\times$ \\
32  & 9.14 & 2.28$\times$ \\
64  & 9.07 & 1.97$\times$ \\
128 & 9.06 & 1.68$\times$ \\
256 & 9.06 & 1.27$\times$ \\

\bottomrule
\end{tabular*}

\label{tab:window_sweep}

\vspace{-2.\baselineskip}
\end{wraptable}

\paragraph{Recurrence Length.}
We fix the local-head partition and vary only $R$.
Table~\ref{tab:window_sweep} reports perplexities of 9.36, 9.14, and 9.07
at $R=16$, $32$, and $64$, with corresponding SSD speedups of
$2.52\times$, $2.28\times$, and $1.97\times$.
At $R=128$ and $256$, perplexity matches the baseline of 9.06, while
speedup decreases to $1.68\times$ and $1.27\times$, respectively. We therefore adopt $R=64$ as the default, as it provides a favorable balance between near-baseline perplexity and an approximately $2\times$ SSD speedup.
Additional ablation studies are reported in Appendices~\ref{app:batch_latency} and~\ref{app:a100}.
\vspace{-1.5pt}

\section{Conclusion} \label{6con}


Revisiting SSD’s uniform-recurrence assumption, we find that long-range contributions concentrate in a few heads, while most operate over short ranges. This pattern persists across input distributions. SERESA exploits this quasi-static structure to selectively restrict recurrence without additional training or input-dependent reselection. Across models with Mamba-based layers, SERESA preserves language modeling and downstream performance while substantially accelerating SSD computation, with robustness across calibration distributions. Its compatibility with quantization and pruning further demonstrates complementarity to existing optimization axes. 


\bibliography{iclr2027_conference}
\bibliographystyle{iclr2027_conference}

\clearpage
\appendix

\begin{leftline}
{
    \LARGE{\textsc{Appendix}}
}
\end{leftline}

\etocdepthtag.toc{mtappendix}
\etocsettagdepth{mtchapter}{none}
\etocsettagdepth{mtappendix}{subsection}
{
    \hypersetup{linkcolor=black}
    \footnotesize
    \tableofcontents
}

\clearpage

\section{Additional Background on Mamba}
\label{app:mamba_background}

\paragraph{Mamba: Selective State Space Models.}
A continuous-time SSM relates the hidden state $h(t)$, input $x(t)$, and
output $y(t)$ as follows~\citep{gu2022efficiently}:
\begin{equation*}
\frac{d h(t)}{dt}
=
A h(t) + B x(t),
\qquad
y(t)=C^\top h(t).
\end{equation*}
Here, $A$ governs state evolution, $B$ writes the input into the state, and
$C$ reads the state into the output.
Discretization with step size $\Delta$ gives the following recurrence, where
$t\in\{1,\ldots,L\}$ indexes sequence positions:
\begin{equation*}
h_t
=
\bar{A}h_{t-1}
+
\bar{B}x_t,
\qquad
y_t=C^\top h_t.
\end{equation*}

Mamba extends this linear time-invariant SSM by making $B_t$, $C_t$, and
$\Delta_t$ input-dependent:
\begin{equation*}
B_t
=
\operatorname{Linear}_{B}(x_t),
\qquad
C_t
=
\operatorname{Linear}_{C}(x_t),
\qquad
\Delta_t
=
\operatorname{softplus}
\left(
    \operatorname{Linear}_{\Delta}(x_t)
\right).
\end{equation*}
The resulting selective recurrence is
\begin{equation*}
h_t
=
\bar{A}_t h_{t-1}
+
\bar{B}_t x_t,
\qquad
y_t=C_t^\top h_t.
\end{equation*}
Here, $\Delta_t$ determines
$\bar{A}_t=\exp(\Delta_t A)$, while $\Delta_t$ and $B_t$ jointly determine
the discretized input projection $\bar{B}_t$.
State retention and input updates can therefore vary across positions and
channels.

Assuming $h_0=0$, unrolling the recurrence gives
\begin{equation*}
y_i
=
\sum_{j=1}^{i}
C_i^\top
\left(
    \prod_{k=j+1}^{i}\bar{A}_k
\right)
\bar{B}_j x_j.
\end{equation*}
Each term in this sum represents the recurrent contribution of the input at
position $j$ to the output at position $i$.
The input projection $\bar{B}_j$ controls the input-to-state update, the
decay product determines how much information is retained, and $C_i$
determines how the propagated state contributes to the output.
Mamba evaluates this input-dependent recurrence with an associative scan using
work linear in sequence length, although scan-based execution is less amenable
to GPU tensor cores optimized for matrix multiplication
~\citep{gu2024mamba}.

\paragraph{Mamba-2: State Space Duality.}
Mamba-2 groups channels into heads and constrains the state transition within
each head to a scalar-times-identity structure.
For head $h$ at position $t$, the transition matrix is
\begin{equation*}
\bar{\mathbf A}_{t,h}
=
\bar{A}_{t,h}I_N,
\qquad
\bar{A}_{t,h}
=
\exp\left(A_h\Delta_{t,h}\right).
\end{equation*}
Here, $I_N$ denotes the $N\times N$ identity matrix, where $N$ is the state dimension. Channels within a head share the scalar decay factor $\bar{A}_{t,h}$, while
head-specific $A_h$ and independent recurrent states yield distinct dynamics
across heads.
Consequently, the cumulative decay between two positions factorizes into
a product of scalars, giving the sequence-level recurrence a lower-triangular
semiseparable matrix structure.

State Space Duality (SSD) exploits this structure through chunk-wise
decomposition.
Explicitly constructing and multiplying the full matrix would incur quadratic
cost in sequence length, whereas SSD evaluates the same full recurrence in
linear complexity.
matrix multiplication computes recurrent contributions within each
chunk, while recurrent states summarize and propagate information across
chunks.
This preserves the full recurrence while enabling intra-chunk computation
on GPU tensor cores~\citep{dao2024transformers}.

\paragraph{Mamba-3: Exponential-Trapezoidal Discretization.}
Mamba-3 generalizes Mamba-2's exponential-Euler discretization to exponential-trapezoidal discretization while retaining an SSD-compatible parallel formulation. It thereby preserves parallel computation while enabling more expressive recurrent dynamics~\citep{lahoti2026mamba3}.

\clearpage

\section{Statistical Analysis of Head-Wise ERL Structure}
\label{app:erl_statistics}

This section reports head-wise ERL imbalance and cross-domain stability across model variants. We measure ERL concentration using the Gini coefficient and the share of total ERL held by the top $p\%$ of heads. We assess cross-domain stability by decomposing log-ERL variation into head, domain, and head--domain interaction effects and computing Spearman rank correlations between domain pairs.

\subsection{Head-Wise ERL Imbalance}
\label{app:Head-Wise ERL Imbalance}

\begin{wraptable}{r}{0.55\textwidth}
\vspace{-1.22\baselineskip}
\centering

\caption{
Head-wise ERL concentration across model variants.
Top $p\%$ denotes the share of total ERL held by the heads with the highest ERL.
}
\label{tab:erl_concentration}

\vspace{-0.4\baselineskip}

\scriptsize
\setlength{\tabcolsep}{4.0pt}
\renewcommand{\arraystretch}{1.10}

\begin{tabular*}{\linewidth}{
    @{\extracolsep{\fill}}
    lccccc
    @{}
}
\toprule
\multicolumn{1}{c}{Model} & Gini & Top 1\% & Top 5\% & Top 10\% & Top 30\% \\
\midrule

Mamba2-1.3B
& 0.8409 & 15.25 & 55.26 & 76.16 & 95.38 \\

Mamba2-2.7B
& 0.8340 & 14.87 & 53.27 & 74.60 & 93.57 \\

Mamba2-8B
& 0.8100 & 14.87 & 49.87 & 69.29 & 93.27 \\

Nemotron-H-8B
& 0.7926 & 10.27 & 42.36 & 66.42 & 92.59 \\

\bottomrule
\end{tabular*}

\vspace{-1.0\baselineskip}
\end{wraptable}

Across the four models, Gini coefficients range from 0.7926 to 0.8409, as shown in Table~\ref{tab:erl_concentration}. The top 10\% of heads account for 66.42--76.16\% of total ERL, while the top 30\% account for over 92\%. Even in Nemotron-H-8B, which has the lowest concentration, these shares are 66.42\% and 92.59\%, respectively. Concentration decreases modestly with model size within the Mamba-2 family, yet the top 10\% of Mamba2-8B heads still account for 69.29\% of total ERL. Thus, long-range recurrent contributions remain concentrated in relatively few heads across model scales and variants.

\subsection{Quasi-Static Structure}
\label{app:quasi-static structure}

\begin{center}
\begin{minipage}{\columnwidth}
\centering
\captionof{table}{
Cross-domain stability of head-wise ERL.
Head, Domain, and H$\times$D give the shares of total log-ERL variation attributed to each effect.
Spearman $\rho$ gives the range of rank correlations across domain pairs.
}
\label{tab:erl_stability}

\vspace{1mm}

\resizebox{0.7\columnwidth}{!}{
\begin{tabular}{lcccc}
\toprule
\multicolumn{1}{c}{Model}
& Head
& Domain
& H$\times$D
& Spearman $\rho$ range \\
\midrule
Mamba2-1.3B
& 98.68\% & 0.32\% & 1.00\% & 0.9775--0.9894 \\
Mamba2-2.7B
& 98.41\% & 0.51\% & 1.08\% & 0.9773--0.9912 \\
Mamba2-8B
& 97.79\% & 0.12\% & 2.09\% & 0.9684--0.9872 \\
Nemotron-H-8B
& 98.91\% & 0.01\% & 1.08\% & 0.9853--0.9918 \\
\bottomrule
\end{tabular}
}
\end{minipage}
\end{center}

We perform a two-way ANOVA on log-ERL with head identity and domain as factors.
Across WikiText-2, CodeParrot, GSM8K, and ZH-Wiki, the head effect explains
97.79--98.91\% of the total variation, as shown in
Table~\ref{tab:erl_stability}. In contrast, the domain effect explains at most
0.51\%, while the head--domain interaction accounts for only 1.00--2.09\%.
Consistent with this result, Spearman rank correlations of head-wise ERL range
from 0.9684 to 0.9918 across all domain pairs. These results indicate that
head-wise ERL differences are dominated by head identity, with only minor
variation induced by the input domain, and that the relative ordering of heads
remains stable across English text, code, math problems, and Chinese text.
Together, the two-way ANOVA and rank-correlation analysis support a
quasi-static head-wise recurrence-length structure.

\clearpage

\section{SERESA Head Partitioning Procedure}
\label{app:head_partitioning}
\begin{algorithm}[htbp]
\caption{Head Partitioning via Effective Recurrence Distributions}
\label{alg:head_partitioning}
\begin{algorithmic}[1]
\Require
    Head set $\mathcal{H}$,
    effective recurrence  distributions
    $\{p_h(\ell)\}_{h\in\mathcal{H}}$,
    maximum recurrence range $L$,
    target recurrence length $R$
\Ensure
    Local-head set $\mathcal{H}_{\mathrm{local}}$ and
    global-head set $\mathcal{H}_{\mathrm{global}}$

\ForAll{$h\in\mathcal{H}$}
    \State $\displaystyle
        \mathrm{ERL}(h)
        \gets
        \sum_{\ell=0}^{L-1}\ell\,p_h(\ell)$
\EndFor

\State Compute the mean ERL:
\State $\displaystyle
    \overline{\mathrm{ERL}}
    \gets
    \frac{1}{|\mathcal{H}|}
    \sum_{h\in\mathcal{H}}\mathrm{ERL}(h)$

\State Determine the number of local heads:
\State $\displaystyle
    K
    \gets
    \left|
    \left\{
        h\in\mathcal{H}
        \mid
        \mathrm{ERL}(h)<\overline{\mathrm{ERL}}
    \right\}
    \right|$

\ForAll{$h\in\mathcal{H}$}
    \State $\displaystyle
        \textit{Coverage}_h(R)
        \gets
        \sum_{\ell=0}^{R-1}p_h(\ell)$
\EndFor

\State Select the $K$ heads with the largest coverage:
\State $\displaystyle
    \mathcal{H}_{\mathrm{local}}
    \gets
    \operatorname{TopK}_{h\in\mathcal{H}}
    \left(\textit{Coverage}_h(R),K\right)$

\State Assign the remaining heads as global heads:
\State $\displaystyle
    \mathcal{H}_{\mathrm{global}}
    \gets
    \mathcal{H}\setminus\mathcal{H}_{\mathrm{local}}$

\State Apply recurrence length $R$ to
    $\mathcal{H}_{\mathrm{local}}$
\State Retain full SSD computation for
    $\mathcal{H}_{\mathrm{global}}$

\State \Return
    $\mathcal{H}_{\mathrm{local}},
    \mathcal{H}_{\mathrm{global}}$
\end{algorithmic}
\end{algorithm}

Algorithm~\ref{alg:head_partitioning} summarizes the head partitioning
procedure of SERESA. Given the effective recurrence distribution
$p_h(\ell)$ of each head, SERESA first computes the head-wise ERL and
the mean ERL across all heads. The local-head budget $K$ is set to the
number of heads whose ERL is below the mean. This step uses the overall
shape of the ERL distribution to determine the number of heads to which
recurrence restriction is applied.

SERESA then computes $\textit{Coverage}_h(R)$, the fraction of effective
recurrent contribution preserved within the target recurrence length
$R$. The $K$ heads with the highest $\textit{Coverage}_h$ are selected as
$\mathcal{H}_{\mathrm{local}}$. Recurrence length $R$ is applied to the
selected heads, while the remaining heads, denoted by
$\mathcal{H}_{\mathrm{global}}$, retain the original Full SSD computation.

\clearpage

\section{Coverage Saturation of Local Heads}
\label{app:coverage_saturation}

We examine how rapidly effective recurrent contributions accumulate with recurrence length in local heads. For Mamba2-2.7B, we fix the local-head set at 81.25\% of all SSD heads and measure $\textit{Coverage}_h(R)$ as $R$ varies from 4 to 2,048.

\begin{table*}[htbp]
\centering
\small
\caption{$\textit{Coverage}_h$ statistics of the fixed local-head set in Mamba2-2.7B across recurrence cutoffs $R$. The partition is calibrated on Pile sequences of length 2,048 and contains 81.25\% of all SSD heads. P10 is the 10th percentile across local heads. The last two columns give the fractions of heads with $\textit{Coverage}_h$ of at least 95\% and 99\%.}
\label{tab:coverage_saturation}
\begin{tabular}{cccccc}
\toprule
$R$ &
Mean Coverage &
Median &
P10 &
Frac. $\ge 95\%$ &
Frac. $\ge 99\%$ \\
\midrule
4    & 84.62\%  & 90.85\%  & 59.21\%  & 30.3\%  & 6.8\%  \\
8    & 89.38\%  & 93.75\%  & 72.54\%  & 42.0\%  & 11.7\% \\
16   & 93.67\%  & 96.53\%  & 84.19\%  & 60.1\%  & 25.2\% \\
32   & 96.68\%  & 98.63\%  & 90.32\%  & 76.1\%  & 45.2\% \\
64   & 98.38\%  & 99.78\%  & 94.52\%  & 88.1\%  & 63.1\% \\
128  & 99.19\%  & 99.99\%  & 96.88\%  & 95.4\%  & 77.7\% \\
256  & 99.58\%  & 100.00\% & 98.39\%  & 99.2\%  & 85.7\% \\
512  & 99.81\%  & 100.00\% & 99.42\%  & 100.0\% & 93.2\% \\
1024 & 99.95\%  & 100.00\% & 99.90\%  & 100.0\% & 98.4\% \\
2048 & 100.00\% & 100.00\% & 100.00\% & 100.0\% & 100.0\% \\
\bottomrule
\end{tabular}
\end{table*}

$\textit{Coverage}_h$ varies substantially across local heads at small cutoffs, as shown in Table~\ref{tab:coverage_saturation}. At $R=4$, mean $\textit{Coverage}_h$ is 84.62\%, but P10 is only 59.21\%. At $R=16$, these values rise to 93.67\% and 84.19\%, and 60.1\% of local heads retain at least 95\% of their contributions.

At $R=64$, mean $\textit{Coverage}_h$ reaches 98.38\%, while P10 reaches 94.52\%. When $R$ equals the Mamba2-2.7B chunk size of $Q=256$, mean $\textit{Coverage}_h$ and P10 rise to 99.58\% and 98.39\%, and 99.2\% of local heads retain at least 95\% of their contributions. All local heads reach 95\% $\textit{Coverage}_h$ at $R=512$, while 98.4\% reach 99\% $\textit{Coverage}_h$ at $R=1024$. Thus, most local contributions accumulate at short lags, while larger cutoffs progressively capture heads with longer tails.

\clearpage

\clearpage

\section{Implementation, Latency Measurement Details, and Experiment Informations}
\label{app:latency_setup}



All latency experiments use an NVIDIA A5000 with CUDA 12.1, PyTorch 2.4.0, and Triton 3.0.0. The three Mamba-2 models use FP16 and chunk size 256; Nemotron-H-8B uses its native BF16 precision and chunk size 128. For each model, baseline and SERESA use identical precision, tensor layout, chunk size, and compilation settings.

\textbf{Perplexity Evaluation.}
\textcolor{black}{In the main perplexity experiments on WikiText-2, C4, and the Pile, we used non-overlapping windows with a length and stride of 2,048 tokens. We reset the recurrent state at the start of each window and evaluated the baseline and SERESA on the same windows. We computed perplexity by exponentiating the mean negative log-likelihood across all tokens contributing to the loss. The input token counts reported below use the GPT-NeoX tokenizer shared by Mamba2-1.3B and Mamba2-2.7B. For WikiText-2, we joined all documents in the \texttt{wikitext-2-raw-v1} test split with two newline characters and evaluated 140 windows (286,720 input tokens). For C4, we used the first 1,100 documents from the English validation shard \texttt{c4-validation.00000-of-00008} of \texttt{allenai/c4}. We evaluated 256 windows (524,288 input tokens) on each of C4 and the Pile.}

We evaluate on three downstream tasks. WikiHop is a QAngaroo multi-hop question answering task over multiple Wikipedia passages, with a variable number of answer candidates per question (2--30). Hyperpartisan is the SemEval 2019 hyperpartisan news detection task, formulated as binary classification. ContractNLI is a three-way NLI task from SCROLLS over contract clauses, with entailment, contradiction, and not-mentioned as the three classes.
All three tasks are evaluated using log-likelihood. 
\textcolor{black}{Given the limitations of Mamba-2 on long inputs, we evaluated only examples for which the combined length of the context, prompt, and longest answer candidate was at most 2,048 tokens. We selected 400 examples per task and model using a fixed seed of 123 and evaluated the baseline and SERESA on identical examples in each comparison. For WikiHop, we stopped sampling once we had collected 400 eligible examples. The number of answer candidates per evaluated example ranged from 2 to 30, with a mean of 10.3 and a median of 8. For Hyperpartisan, 597, 597, 595, and 592 examples passed the length filter for Mamba2-1.3B, Mamba2-2.7B, Mamba2-8B, and Nemotron-H-8B, respectively. Each model's evaluation sample comprised 262 \texttt{not hyperpartisan} and 138 \texttt{hyperpartisan} examples. For ContractNLI, 457, 457, 492, and 459 examples passed the length filter in the same model order. The counts for \texttt{not-mentioned}, \texttt{entailment}, and \texttt{contradiction}, respectively, were $(201, 162, 37)$ for both Mamba2-1.3B and Mamba2-2.7B, $(196, 166, 38)$ for Mamba2-8B, and $(199, 166, 35)$ for Nemotron-H-8B.}

After kernel compilation, we perform 15 warm-up iterations and report mean latency over 50 runs. Each run is timed with CUDA events and explicit device synchronization. SSD core latency includes full computation for global heads, restricted intra-chunk computation for local heads, and boundary correction. Head permutation is applied to the relevant weights once at model loading and incurs no additional operation during the forward pass. Input and output projections, causal convolution, and other model components are excluded. We compute SSD core speedups against each model's native SSD kernel \texttt{mamba\_chunk\_scan\_combined} under identical settings.

\textbf{Selection of the Recurrence Length.}
\textcolor{black}{$R$ is set directly as a hyperparameter, and ERL and Coverage determine the partition into local and global heads. We selected the default $R=64$ on a Pile validation subset (256 windows of 2,048 tokens, totaling 524K tokens) disjoint from both the final evaluation segment and the calibration documents. On Mamba2-2.7B, we evaluated $R\in\{16,32,64,128,256\}$ with the head partition (81.25\% local heads) and boundary correction held fixed. We measured SSD core speedup at a batch size of 16 and an input length of 2,048 tokens. Increasing $R$ from 32 to 64 reduced the relative perplexity increase from 1.46\% to 0.34\%, with a modest decrease in speedup from 2.31× to 2.01×. At $R=128$, the perplexity increase fell to 0.09\%, and the speedup dropped to 1.62×. We therefore selected $R=64$ to retain near-dense perplexity while achieving an approximately 2× SSD core speedup. We fixed $R=64$ across all models and datasets, determined each model's head partition once using its calibration data, and kept that partition fixed throughout evaluation.}

\textbf{Prefill Profiling.}
\textcolor{black}{We obtained the SSD shares reported in the introduction by running \texttt{state-spaces/mamba2-2.7b} in FP16 on an RTX A5000. We used a batch size of 8, an input length of 2,048 tokens, a chunk size of 256, and \texttt{num\_last\_tokens=1}. Synthetic token IDs were generated with a fixed seed of 9997. Across all 64 layers, SSD accounted for 4.20\,TFLOPs (4.74\%) of the total 88.5\,TFLOPs, while the input and output projections together accounted for 95.2\%. We measured latency with CUDA events over 50 runs after 15 warm-up runs. Total prefill latency was 1,415\,ms, with 282\,ms (19.9\%) spent on SSD, 674\,ms on the input projection, 330\,ms on the output projection, 45\,ms on normalization, and 37\,ms on 1D convolution. Replacing the internal SSD operations with a no-op that returned an output of the same shape reduced peak allocated GPU memory by 3.81\% relative to the baseline run. We used this reduction to estimate the contribution of SSD activations and temporary buffers to peak memory usage.}

For DuoAttention, we train per-head gates $\alpha_h$ for 300 steps
(warm-started at 150) using
$\mathcal{L}=\mathcal{L}_{\mathrm{CE}}+0.02\|\boldsymbol{\alpha}\|_1$
and Adam with cosine LR $0.08\!\rightarrow\!0.005$, then threshold
$\alpha_h$ to match the $81.25\%$ local-head budget. Local heads use a recurrence length of $R=64$.

\clearpage

\section{Calibration Cost and Partition Stability}
\label{app:calibration_stability}

SERESA determines a local/global head partition once from head-wise ERL and $\textit{Coverage}_h$ measured on calibration data, then fixes it throughout deployment. We evaluate partition stability across calibration sizes and the one-time wall-clock calibration cost.

Each calibration sample is one sequence of length $2{,}048$ at batch size 1. The default $n=5$ therefore uses $10{,}240$ tokens. Let $S_n$ denote the
local-head set selected from $n$ calibration sequences. We measure partition
stability against the reference set $S_{20}$ using Jaccard similarity:
\begin{equation*}
    J(S_n,S_{20})
    =
    \frac{
        \left|S_n \cap S_{20}\right|
    }{
        \left|S_n \cup S_{20}\right|
    }.
    \label{eq:partition_jaccard}
\end{equation*}
\begin{table}[htbp]
    \centering
    \caption{Head-partition stability and calibration cost across calibration sizes.
    $n$ is the number of length-$2{,}048$ sequences at batch size 1.
    Jaccard similarity uses the $n=20$ partition as reference.
    Random gives the chance-level approximation $\frac{p}{2-p}$ for local-head ratio $p$.
    Time is the one-time offline calibration time for $n=5$ on a single NVIDIA A5000.
    }
    \label{tab:calibration_stability}
    \resizebox{\linewidth}{!}{
    \begin{tabular}{lccccc}
        \toprule
        \multicolumn{1}{c}{Model}
        & Local-head ratio
        & $n=1$
        & $n=5$
        & Random
        & Time at $n=5$ \\
        \midrule
        Mamba2-1.3B
        & 83.19\%
        & 0.9813
        & 0.9934
        & 0.712
        & 46 s \\

        Mamba2-2.7B
        & 81.25\%
        & 0.9695
        & 0.9892
        & 0.684
        & 62 s \\

        Mamba2-8B
        & 79.49\%
        & 0.9597
        & 0.9866
        & 0.660
        & 87 s \\

        Nemotron-H-8B
        & 78.38\%
        & 0.9798
        & 0.9930
        & 0.644
        & 48 s \\
        \midrule
        \multicolumn{1}{c}{\textbf{Range}}
        & 78.38--83.19\%
        & \textbf{0.960--0.981}
        & \textbf{0.987--0.993}
        & 0.644--0.712
        & 46--87 s \\
        \bottomrule
    \end{tabular}
    }
\end{table}

As shown in Table~\ref{tab:calibration_stability}, a single sequence yields Jaccard similarity of 0.9597--0.9813 with the reference partition. Five sequences raise it to 0.9866--0.9934, well above the random baseline of 0.644--0.712. Thus, the high overlap cannot be attributed solely to the large local-head ratio.

The default calibration takes 46--87 seconds per model on one NVIDIA A5000 and is performed only once before deployment. Inference requires neither ERL computation nor further head selection. ERL and $\textit{Coverage}_h$ accumulate recurrent-contribution statistics sequentially across heads, without materializing all head-wise mixing matrices. Peak auxiliary memory is therefore $O(L^2)$ rather than $O(HL^2)$. The stable partition obtained from few samples supports a quasi-static head-wise recurrence structure rather than a sample-sensitive, task-specific search.

\clearpage

\section{Additional Results}
\label{app:additional_results}

\begin{table}[htbp]
\centering
\caption{Perplexity and SSD core latency with an additional GHOST
25\% pruning configuration. Bold indicates the best result among
non-baseline methods in each column.}
\label{tab:ghost25_results}
\small
\setlength{\tabcolsep}{4pt}
\begin{tabular}{@{}llcccccc@{}}
\toprule
\multicolumn{1}{c}{Model} & \multicolumn{1}{c}{Method} & Config. & Pile & WikiText-2 & C4
& SSD (ms) & Speedup \\
\midrule
\multirow{5}{*}{Mamba2-1.3B}
& Baseline & -- & 6.99 & 10.42 & 14.78 & 7.47 & 1.00$\times$ \\
& SSDi8 & 8-bit & 7.04 & 10.55 & 14.89 & 5.86 & 1.27$\times$ \\
& GHOST & $N$ (25\%) & 7.16 & 11.12 & 14.95 & 5.88 & 1.27$\times$ \\
& GHOST & $N$ (50\%) & 7.25 & 11.77 & 15.71 & 4.81 & 1.55$\times$ \\
& SERESA (ours) & 83.19\% & \textbf{7.01} & \textbf{10.43} & \textbf{14.80}
& \textbf{3.70} & \textbf{2.02$\times$} \\
\midrule
\multirow{5}{*}{Mamba2-2.7B}
& Baseline & -- & 6.28 & 9.06 & 13.26 & 9.37 & 1.00$\times$ \\
& SSDi8 & 8-bit & 6.30 & 9.13 & 13.32 & 7.17 & 1.31$\times$ \\
& GHOST & $N$ (25\%) & 6.35 & 9.65 & 13.30 & 7.35 & 1.27$\times$ \\
& GHOST & $N$ (50\%) & 6.61 & 10.11 & 13.74 & 6.25 & 1.50$\times$ \\
& SERESA (ours) & 81.25\% & \textbf{6.29} & \textbf{9.07}
& \textbf{13.27} & \textbf{4.76} & \textbf{1.97$\times$} \\
\midrule
\multirow{5}{*}{Mamba2-8B}
& Baseline & -- & 5.99 & 7.25 & 9.96 & 15.76 & 1.00$\times$ \\
& SSDi8 & 8-bit & 6.06 & 7.41 & 10.08 & 12.33 & 1.28$\times$ \\
& GHOST & $N$ (25\%) & 6.12 & 7.38 & 10.13 & 12.35 & 1.28$\times$ \\
& GHOST & $N$ (50\%) & 6.58 & 7.90 & 10.81 & 9.50 & 1.66$\times$ \\
& SERESA (ours) & 79.49\% & \textbf{6.01} & \textbf{7.26}
& \textbf{9.98} & \textbf{8.85} & \textbf{1.78$\times$} \\
\midrule
\multirow{5}{*}{Nemotron-H-8B}
& Baseline & -- & 7.59 & 8.43 & 13.57 & 15.34 & 1.00$\times$ \\
& SSDi8 & 8-bit & 7.83 & 8.72 & 14.09 & 12.17 & 1.26$\times$ \\
& GHOST & $N$ (25\%) & 8.08 & 8.67 & 14.07 & 12.34 & 1.24$\times$ \\
& GHOST & $N$ (50\%) & 8.56 & 9.30 & 14.98 & 9.57 & 1.60$\times$ \\
& SERESA (ours) & 78.38\% & \textbf{7.59} & \textbf{8.36}
& \textbf{13.54} & \textbf{8.77} & \textbf{1.75$\times$} \\
\bottomrule
\end{tabular}
\end{table}

Table~\ref{tab:ghost25_results} extends the comparison in Table~\ref{tab:ssd_performance}
with a less aggressive GHOST configuration that prunes 25\% of the
state dimensions. All SSD core latency measurements use batch size 16
and sequence length 2,048; speedups are relative to the full SSD
baseline. Lower perplexity and latency are better.


Reducing GHOST's pruning ratio from 50\% to 25\% lowers perplexity across all four models and three datasets, while reducing its SSD core speedup from $1.50$--$1.66\times$ to $1.24$--$1.28\times$. On Mamba2-8B, GHOST at 25\% pruning achieves a $1.28\times$ speedup with perplexities of 6.12, 7.38, and 10.13 on Pile, WikiText-2, and C4, respectively. SERESA achieves a $1.78\times$ speedup on the same model while keeping perplexity within 0.02 of the baseline on all three datasets. Across all four models, SERESA maintains near-baseline perplexity with SSD core speedups of $1.75$--$2.02\times$.

\begin{table}[htbp]
\centering
\caption{\textcolor{black}{Downstream accuracy (\%) on WikiHop, Hyperpartisan, and
ContractNLI. All methods use the same evaluation examples within each
model--task pair. GHOST prunes 50\% of the state dimensions.}}
\label{tab:additional_downstream_accuracy}
\small
\setlength{\tabcolsep}{4pt}
\begin{tabular}{@{}llcccc@{}}
\toprule
\multicolumn{1}{@{}c}{Model} & \multicolumn{1}{c}{Task} & Baseline & SERESA & SSDi8 INT8 & GHOST 50\% \\
\midrule
\multirow{3}{*}{Mamba2-1.3B}
& WikiHop       & 25.25 & 25.00 & 24.50 & 23.50 \\
& Hyperpartisan & 63.50 & 62.75 & 62.50 & 63.75 \\
& ContractNLI   & 13.00 & 13.25 & 12.00 & 13.25 \\
\midrule
\multirow{3}{*}{Mamba2-2.7B}
& WikiHop       & 27.25 & 27.00 & 28.00 & 26.00 \\
& Hyperpartisan & 63.75 & 63.75 & 64.25 & 64.25 \\
& ContractNLI   & 17.25 & 16.75 & 18.25 & 22.25 \\
\midrule
\multirow{3}{*}{Mamba2-8B}
& WikiHop       & 36.00 & 35.00 & 34.75 & 33.25 \\
& Hyperpartisan & 45.25 & 45.75 & 44.75 & 41.75 \\
& ContractNLI   & 48.75 & 48.75 & 47.75 & 49.00 \\
\midrule
\multirow{3}{*}{Nemotron-H-8B}
& WikiHop       & 43.25 & 43.00 & 42.25 & 42.75 \\
& Hyperpartisan & 74.25 & 73.25 & 72.25 & 75.25 \\
& ContractNLI   & 28.50 & 30.25 & 25.75 & 20.25 \\
\bottomrule
\end{tabular}
\end{table}

\paragraph{Downstream Accuracy Comparison.}

\textcolor{black}{We extend the downstream evaluation in the main text to include
SSDi8 with INT8 quantization and GHOST with 50\% state-dimension pruning.
For each model--task pair, all four methods are evaluated on the same
400 examples selected after applying the 2,048-token input limit.}

\textcolor{black}{Across the 12 model--task pairs in
Table~\ref{tab:additional_downstream_accuracy}, the mean absolute
accuracy difference from the full-recurrence baseline is 0.54 percentage
points for SERESA, 1.13 for SSDi8, and 2.10 for GHOST. The maximum
absolute differences are 1.75, 2.75, and 8.25 percentage points,
respectively. Among the evaluated configurations, SERESA has the smallest
average deviation from baseline accuracy.}

\paragraph{Zero-shot Evaluation.}

\textcolor{black}{To further assess the effect of SERESA on general language understanding and reasoning, we compared SERESA with the full-recurrence baseline across four models on six zero-shot tasks.}

\begin{table}[htbp]
\centering
\caption{\textcolor{black}{We evaluate the full-recurrence baseline and SERESA
on six zero-shot tasks across all four models.
Table~\ref{tab:additional_zeroshot_results} reports LAMBADA perplexity
and task-level accuracy. The mean accuracy differs by at most
0.11 percentage points for each model, and LAMBADA perplexity
decreases with SERESA on all four models.}}
\label{tab:additional_zeroshot_results}
\small
\setlength{\tabcolsep}{3pt}

\newcommand{\zeroshotpair}[2]{%
  \begin{tabular}[c]{@{}c@{}}#1\\#2\end{tabular}%
}

\resizebox{\linewidth}{!}{%
\begin{tabular}{@{}llcccccccc@{}}
\toprule
\multicolumn{1}{@{}c}{Model} & \multicolumn{1}{c}{Method}
& \zeroshotpair{LAMBADA}{PPL $\downarrow$}
& \zeroshotpair{LAMBADA}{Acc.}
& \zeroshotpair{HellaSwag}{Norm.}
& PIQA
& WinoGrande
& ARC-Easy
& \zeroshotpair{ARC-Challenge}{Norm.}
& \zeroshotpair{Mean}{Acc.} \\
\midrule
Mamba2-1.3B
& \zeroshotpair{\rlap{Baseline}\phantom{SERESA}}{SERESA}
& \zeroshotpair{5.017}{4.883}
& \zeroshotpair{65.52}{66.31}
& \zeroshotpair{59.93}{60.00}
& \zeroshotpair{73.34}{73.29}
& \zeroshotpair{61.09}{60.77}
& \zeroshotpair{64.18}{64.14}
& \zeroshotpair{33.45}{33.19}
& \zeroshotpair{59.58}{59.62} \\
\midrule
Mamba2-2.7B
& \zeroshotpair{\rlap{Baseline}\phantom{SERESA}}{SERESA}
& \zeroshotpair{4.093}{4.041}
& \zeroshotpair{69.53}{69.96}
& \zeroshotpair{66.58}{66.59}
& \zeroshotpair{76.44}{76.28}
& \zeroshotpair{63.61}{63.77}
& \zeroshotpair{69.44}{69.53}
& \zeroshotpair{36.35}{36.43}
& \zeroshotpair{63.66}{63.76} \\
\midrule
Mamba2-8B
& \zeroshotpair{\rlap{Baseline}\phantom{SERESA}}{SERESA}
& \zeroshotpair{3.618}{3.600}
& \zeroshotpair{70.87}{71.12}
& \zeroshotpair{77.65}{77.68}
& \zeroshotpair{79.82}{79.82}
& \zeroshotpair{71.82}{71.98}
& \zeroshotpair{75.97}{76.01}
& \zeroshotpair{47.87}{48.04}
& \zeroshotpair{70.67}{70.78} \\
\midrule
Nemotron-H-8B
& \zeroshotpair{\rlap{Baseline}\phantom{SERESA}}{SERESA}
& \zeroshotpair{3.829}{3.788}
& \zeroshotpair{66.68}{67.03}
& \zeroshotpair{80.45}{80.55}
& \zeroshotpair{80.03}{80.09}
& \zeroshotpair{73.09}{73.09}
& \zeroshotpair{82.37}{82.37}
& \zeroshotpair{57.42}{57.42}
& \zeroshotpair{73.34}{73.42} \\
\bottomrule
\end{tabular}%
}
\end{table}

\textcolor{black}{
As shown in Table~\ref{tab:additional_zeroshot_results},
SERESA maintained zero-shot performance comparable to that of the baseline across all four models.
Averaged over the six tasks, accuracy was slightly higher with SERESA for each model, with gains of at most 0.11 percentage points.
SERESA also reduced LAMBADA perplexity relative to the baseline for all four models.
These results indicate that selectively restricting recurrence has a limited effect on general language understanding and reasoning performance.
}

\clearpage

\section{Mamba-3 Head Structure and Quality}
\label{app:mamba3}

We analyze the distribution and cross-domain ordering of head-wise effective recurrence length in Mamba-3. Using the recurrent-contribution-based ERL definition from the main text, we evaluate SISO-1.5B and MIMO-1.5B~\citep{lahoti2026mamba3} on Pile, CodeParrot, GSM8K, and ZH-Wiki.

\begin{table}[htbp]
\centering
\caption{
Head-wise ERL concentration and cross-domain ordering stability in Mamba-3.
Gini values are ranges across the four domains, rounded to two decimal places.
Spearman $\rho$ gives the range of head-wise rank correlations across domain pairs.
}
\label{tab:mamba3_erl}
\small
\begin{tabular}{lcc}
\hline
\multicolumn{1}{c}{Model} & Gini & Spearman $\rho$ \\
\hline
SISO-1.5B & $0.75$--$0.76$ & $0.9734$--$0.9928$ \\
MIMO-1.5B & $0.75$--$0.77$ & $0.9801$--$0.9923$ \\
\hline
\end{tabular}
\end{table}

Both variants exhibit Gini coefficients of $0.75$--$0.77$, indicating substantial head-wise ERL imbalance, as shown in Table~\ref{tab:mamba3_erl}. Spearman correlations remain high across all domain pairs, ranging from $0.9734$ to $0.9928$ for SISO-1.5B and from $0.9801$ to $0.9923$ for MIMO-1.5B. The ordering of high-ERL heads thus remains stable across natural language, code, math problems, and Chinese text. These results extend the quasi-static head-wise recurrence structure observed in Mamba-2 to both Mamba-3 variants.

\paragraph{Quality under a Fixed Recurrence Length.} We apply the ERL- and $\textit{Coverage}_h$-based partition policy from the main text and restrict local-head recurrence to $R=64$.

\begin{table}[htbp]
\centering
\caption{
Quality under length-$64$ recurrence restriction in Mamba-3.
The local-head ratio is averaged over five calibration draws, and the local-head count is the corresponding rounded average.
Relative $\Delta$PPL is the percentage increase over each model's baseline.
}
\label{tab:mamba3_window64}
\small
\begin{tabular}{lccccc}
\toprule
\multicolumn{1}{c}{\multirow{2}{*}[-2pt]{Model}}
& \multirow{2}{*}[-2pt]{Local-head ratio}
& \multirow{2}{*}[-2pt]{Local heads}
& \multicolumn{3}{c}{Relative $\Delta$PPL in \%} \\
\cmidrule(lr){4-6}
& &
& Pile
& WikiText-2
& C4 \\
\midrule
SISO-1.5B
& $72.54\%$
& $1114/1536$
& $+1.123$
& $+1.073$
& $+0.368$ \\
MIMO-1.5B
& $73.89\%$
& $1135/1536$
& $+1.098$
& $+0.996$
& $+0.388$ \\
\bottomrule
\end{tabular}
\end{table}

Both models restrict recurrence in approximately $73\%$ of heads while keeping the relative PPL increase below $1.2\%$ on Pile, WikiText-2, and C4, as shown in Table~\ref{tab:mamba3_window64}. The increase is below $0.4\%$ on C4 and approximately $1\%$ on Pile and WikiText-2. These results are consistent with local-head contributions being concentrated within $R=64$ and show that the head-wise recurrence policy preserves quality across both Mamba-3 variants.

\paragraph{Sensitivity to the Local-Head Budget.}
\textcolor{black}{For Mamba3-SISO-1.5B, we measured perplexity at varying proportions of local heads while fixing the recurrence length at $R=64$ and keeping the head selection criterion fixed. We evaluated perplexity on 20 windows of 2,048 tokens each drawn from WikiText-2.}

\begin{table}[htbp]
\centering
\caption{\textcolor{black}{Local-head ratio sweep on Mamba3-SISO-1.5B with $R=64$. The bold row marks the mean-ERL budget.}}
\label{tab:mamba3_budget_sweep}
\small
\begin{tabular}{cc}
\toprule
Local-head ratio & WikiText-2 relative $\Delta$PPL \\
\midrule
63.00\% & $+0.05\%$ \\
67.00\% & $+0.45\%$ \\
70.00\% & $+0.71\%$ \\
\textbf{72.54\%} & $\mathbf{+1.07\%}$ \\
75.00\% & $+1.72\%$ \\
80.00\% & $+4.19\%$ \\
90.00\% & $+15.74\%$ \\
\bottomrule
\end{tabular}
\end{table}

\textcolor{black}{Table~\ref{tab:mamba3_budget_sweep} reports relative changes in PPL from the dense baseline across local-head fractions. PPL remained within $\pm 0.05\%$ of the baseline for fractions of 50--63\%. At the Mean-ERL budget of 72.54\%, PPL was already 1.07\% higher than the baseline. The increase reached 4.19\% and 15.74\% at local-head fractions of 80\% and 90\%, respectively.}

\paragraph{Prefill Latency on Mamba-3 SISO.}
\textcolor{black}{We benchmarked prefill latency for Mamba3-SISO-1.5B on an NVIDIA RTX A5000 with a batch size of 1, an input length of 8,192 tokens, and a chunk size of 128. We applied the SERESA kernel with a local-head fraction of 72.54\% and a recurrence length of $R=64$. We measured latency for the reconstructed dense implementation and SERESA in separate runs.}

\begin{table}[htbp]
\centering
\caption{\textcolor{black}{Prefill latency on Mamba3-SISO-1.5B at batch size 1
and sequence length 8,192. SERESA uses a local-head ratio of
72.54\% and a recurrence length of $R=64$.}}
\label{tab:mamba3_latency}
\small
\begin{tabular}{lccc}
\toprule
Measurement & dense (ms) & SERESA (ms) & Speedup \\
\midrule
SSD core & 68.6 & 54.0 & $1.27\times$ \\
End-to-end prefill & 378.4 & 354.2 & $1.07\times$ \\
\bottomrule
\end{tabular}
\end{table}

\textcolor{black}{As shown in Table~\ref{tab:mamba3_latency}, SERESA achieved speedups of $1.26\times$ for the SSD core and $1.06\times$ for end-to-end prefill over the reconstructed dense implementation. When both implementations were benchmarked within the same run, SERESA with a local-head fraction of 72.54\% achieved speedups of $1.27\times$ for the SSD core and $1.07\times$ for end-to-end prefill.}

\clearpage

\section{Long-Context Perplexity and Passkey Retrieval}
\label{app:long_context}

We further evaluate SERESA under long-context settings on Nemotron-H-8B,
using PG-19 perplexity~\citep{rae2020compressive} and passkey retrieval.
We use Nemotron-H-8B to avoid confounding the evaluation with the
long-context limitations observed in Mamba-2. Using 2K-token calibration
sequences, the ERL-derived budget sets the local-head ratio to 78.38\%,
and $\textit{Coverage}_h(128)$ selects the local heads. We keep this
partition and the recurrence length $R=128$ fixed across sequence lengths
from 2K to 32K.

For passkey retrieval, we use the RULER NIAH multi-key
task~\citep{hsieh2024ruler}, which combines multiple key--value pairs
with decoy entries. Following the official RULER protocol, we report
target-value retrieval accuracy. Sequence length is defined by the
GPT-NeoX-tokenized haystack length~\citep{black-etal-2022-gpt}.
For both the baseline and SERESA, autoregressive answer generation is performed without KV/state caching: at each generation step, we recompute a full prefill over the entire sequence accumulated up to that step, rather than using incremental decoding from cached states.

\begin{table}[htbp]
\centering
\caption{Long-context perplexity and passkey retrieval results.
\textcolor{black}{\textcolor{black}{At each sequence length, we evaluated the baseline and SERESA with 300 passkey prompts per run. Within each run, both methods received the same prompts. For each method, we report the mean accuracy across the two runs.}}}
\label{tab:long_context}
\small
\begin{tabular}{c|cc|cc}
\toprule
& \multicolumn{2}{c|}{PG19 Perplexity}
& \multicolumn{2}{c}{Passkey Retrieval} \\
Seq. Len.
& Baseline
& SERESA
& Baseline
& SERESA \\
\midrule
2K  & 11.10 & 11.12 & 98.7\% & 99.3\% \\
4K  & 11.74 & 11.73 & 98.0\% & 98.0\% \\
8K  & 11.85 & 11.89 & 94.0\% & 92.7\% \\
16K & 10.73 & 10.79 & 88.0\% & 89.3\% \\
32K & 10.40 & 10.43 & 64.7\% & 64.0\% \\
\bottomrule
\end{tabular}
\end{table}

Table~\ref{tab:long_context} shows that SERESA closely preserves the
language-modeling quality of the baseline across sequence lengths from 2K to
32K. The relative PG19 perplexity difference remains within 0.6\% at every evaluated length, including 32K, despite the recurrence policy being determined at a much
shorter calibration length. Passkey retrieval exhibits a similarly small
gap between the two models: the absolute difference remains within
1.3 percentage points across all sequence lengths. At 32K, retrieval
accuracy decreases for both the baseline and SERESA to 64.7\% and
64.0\%, respectively, suggesting that the degradation at the longest
context is primarily associated with sequence length rather than the
recurrence restriction introduced by SERESA. Overall, these results show
that SERESA preserves both long-context language modeling and information
retrieval behavior while restricting recurrence in the majority of SSD
heads.

\paragraph{Retrieval on Pure Mamba-2.}
\textcolor{black}{Following the Nemotron-H-8B evaluation, we examined how restricting recurrence affects retrieval accuracy in pure Mamba-2 models, which contain no attention layers. We evaluated Mamba2-1.3B, Mamba2-2.7B, and Mamba2-8B at context lengths of 4K and 8K tokens.}

\begin{table}[htbp]
\centering
\caption{\textcolor{black}{Retrieval accuracy on pure Mamba-2 models
at 4K and 8K context lengths.}}
\label{tab:mamba2_retrieval}
\small
\begin{tabular}{lccc}
\toprule
Model & Context length & Baseline & SERESA \\
\midrule
\multirow{2}{*}{Mamba2-1.3B}
 & 4K  & 100.0\% & 100.0\% \\
 & 8K  & 100.0\% & 99.5\%  \\
\midrule
\multirow{2}{*}{Mamba2-2.7B}
 & 4K  & 100.0\% & 99.0\% \\
 & 8K  & 92.0\%  & 91.0\% \\
\midrule
\multirow{2}{*}{Mamba2-8B}
 & 4K  & 100.0\% & 100.0\% \\
 & 8K  & 84.5\%  & 97.5\%  \\
\bottomrule
\end{tabular}
\end{table}


\textcolor{black}{
As shown in Table~\ref{tab:mamba2_retrieval}, retrieval accuracy differed by at most 1.0 percentage point between SERESA and the dense baseline for Mamba2-1.3B and Mamba2-2.7B at both 4K and 8K. For Mamba2-8B, both methods achieved 100\% accuracy at 4K, while SERESA improved accuracy from 84.5\% to 97.5\% at 8K, a gain of 13.0 percentage points.
}

\textcolor{black}{
For Mamba2-8B at 8K, retrieval accuracy increased as the recurrence window shortened, from 84.5\% with dense recurrence to 88.0\% at $R=256$ and 97.5\% at $R=64$. This trend is consistent with prior observations that retaining excessive past information can degrade performance on contexts longer than those seen during training and that forgetting can mitigate this degradation~\citep{chen2025stuffed}. Restricting recurrence in the same number of randomly selected heads reduced accuracy to 0\%. These results highlight the importance of SERESA's head selection criterion for preserving full recurrence in heads that need to retain long-range information.
}

\clearpage

\section{Batch Sizes and Sequence Lengths}
\label{app:batch_latency}
\begin{table}[htbp]
\centering
\small
\setlength{\tabcolsep}{9pt}
\renewcommand{\arraystretch}{1.15}

\caption{
SSD core latency of Mamba2-2.7B across batch sizes at sequence length 2K.
SERESA uses a local-head ratio of 81.25\% and recurrence length $R=64$.
All latency values are in milliseconds.
}
\label{tab:batch_latency}

\begin{tabular}{cccc}
\toprule
Batch Size
& Baseline
& SERESA
& Speedup \\
\midrule
1  & 0.50  & 0.29  & $1.724\times$ \\
2  & 0.99  & 0.53  & $1.868\times$ \\
4  & 2.16  & 1.08  & $2.000\times$ \\
8  & 4.48  & 2.21  & $2.027\times$ \\
16 & 9.37  & 4.76  & $1.968\times$ \\
32 & 17.99 & 9.09  & $1.979\times$ \\
64 & 36.04 & 18.09 & $1.992\times$ \\
\bottomrule
\end{tabular}
\end{table}

We evaluate the SSD core latency of Mamba2-2.7B across batch sizes
at a fixed sequence length of 2K in Table~\ref{tab:batch_latency}.
SERESA achieves $1.724\times$ and $1.868\times$ speedups at
batch sizes 1 and 2, respectively. The smaller gains at low batch
sizes are consistent with fixed kernel-launch and scheduling overhead,
which accounts for a larger fraction of latency when the per-kernel
workload is small. From batch size 4 onward, the speedup remains within
$1.968$--$2.027\times$, peaking at batch size 8 and reaching
$1.992\times$ at batch size 64. These results show that SERESA provides
consistent SSD core acceleration across a wide range of batch sizes.

\begin{table}[htbp]
\centering
\small
\setlength{\tabcolsep}{9pt}
\renewcommand{\arraystretch}{1.15}

\caption{
SSD core latency of Mamba2-2.7B across sequence lengths at batch size 16.
SERESA uses a local-head ratio of 81.25\% and recurrence length $R=64$.
All latency values are in milliseconds.
}
\label{tab:seq_latency}

\begin{tabular}{cccc}
\toprule
Sequence Length
& Baseline
& SERESA
& Speedup \\
\midrule
2K  & 9.37  & 4.76  & $1.968\times$ \\
4K  & 19.54 & 10.05 & $1.944\times$ \\
8K  & 40.08 & 20.56 & $1.949\times$ \\
12K & 60.36 & 30.95 & $1.950\times$ \\
16K & 80.05 & 41.45 & $1.931\times$ \\
\bottomrule
\end{tabular}
\end{table}

We evaluate the SSD core latency of Mamba2-2.7B across sequence lengths
at a fixed batch size of 16 in Table~\ref{tab:seq_latency}.
SERESA achieves a $1.968\times$ speedup at 2K tokens. From 4K to 16K
tokens, the speedup remains within $1.931$--$1.950\times$, while the
latency of both the baseline and SERESA grows approximately linearly
with sequence length. This indicates that the computational benefit of
head-wise recurrence restriction remains stable as context length scales.

\clearpage

\section{Additional Evaluation \textcolor{black}{across Architectures and Hardwares}}
\label{app:a100}

\paragraph{Comparison with SSDi8 and GHOST on NVIDIA A100}
We additionally evaluate Mamba2-2.7B on an NVIDIA A100 GPU to examine
whether the SSD acceleration observed on the NVIDIA A5000 transfers to a
different accelerator. We use the same batch size of 16 and sequence
length of 2,048 as in the main latency evaluation. Table~\ref{tab:a100}
reports perplexity and SSD core latency, with speedup normalized to the native SSD kernel on the A100.

\begin{table}[htbp]
\centering
\caption{
Perplexity and SSD core latency of Mamba2-2.7B on an NVIDIA A100
(batch size 16, sequence length 2,048).
Speedup is measured relative to the native SSD kernel on the same GPU.
}
\label{tab:a100}
\small
\setlength{\tabcolsep}{4.8pt}
\begin{tabular}{lcccccc}
\toprule
\multicolumn{1}{c}{Method} & Config.
& Pile
& WikiText-2
& C4
& SSD (ms)
& Speedup \\
\midrule
Baseline
& -- & 6.2745 & 9.0608 & 13.2607
& 4.32 & 1.000$\times$ \\

SSDi8
& 8-bit & 6.3004 & 9.1304 & 13.3167
& 4.84 & 0.893$\times$ \\

GHOST
& $N$ (50\%) & 6.6147 & 10.1140 & 13.7354
& 3.54 & 1.220$\times$ \\

SERESA (ours)
& 81.25\% & \textbf{6.2915} & \textbf{9.0705} & \textbf{13.2668}
& \textbf{2.73} & \textbf{1.582$\times$} \\
\bottomrule
\end{tabular}
\end{table}

SERESA achieves a $1.582\times$ SSD speedup over the native 
kernel on A100 while maintaining perplexity close to the baseline.
The relative perplexity increases are only 0.27\%, 0.11\%, and 0.05\%
on Pile, WikiText-2, and C4, respectively. In comparison, GHOST achieves
a $1.220\times$ speedup but incurs substantially larger perplexity
increases, while SSDi8 is slower than the native kernel
($0.893\times$) in this setting.

The relative speedups on A100 are lower than those observed on the
NVIDIA A5000 in the main experiments. On Mamba2-2.7B, the A5000 results
show speedups of $1.31\times$, $1.50\times$, and $1.97\times$ for
SSDi8, GHOST, and SERESA, respectively, whereas the corresponding A100
results are $0.893\times$, $1.220\times$, and $1.582\times$.
Thus, the benefit of each optimization depends on the underlying
hardware and native SSD implementation. In particular, the INT8
execution used by SSDi8 provides a measurable gain on the A5000 but
does not outperform the native  kernel on the A100 under this
configuration.

Despite these hardware-dependent differences, SERESA remains effective
across both GPUs. It provides the largest SSD acceleration among the
evaluated methods on both the A5000 and A100 while preserving
near-baseline perplexity. This result indicates that eliminating
unnecessary recurrence computation provides acceleration beyond a
single GPU configuration, although the realized speedup depends on
the efficiency of the hardware-specific baseline.

\paragraph{\textcolor{black}{SERESA Performance across Varying Model Sizes on NVIDIA RTX A5000.}}

\textcolor{black}{We evaluate SERESA across six Mamba-2 models ranging from
130M to 8B parameters on the NVIDIA RTX A5000.
Table~\ref{tab:a5000_model_sizes} reports the local-head ratio, relative
change in WikiText-2 perplexity, SSD-core speedup, and end-to-end prefill
speedup for each model.}

\begin{table}[htbp]
\centering
\caption{\textcolor{black}{SERESA performance across six Mamba-2 model sizes on NVIDIA RTX A5000. Speedups and relative changes in WikiText-2
perplexity ($\Delta$PPL) are measured against the full-recurrence
baseline for each model. E2E denotes end-to-end prefill.}}
\label{tab:a5000_model_sizes}
\small
\setlength{\tabcolsep}{5pt}
\begin{tabular}{lcccc}
\toprule
Model & Local-head ratio & $\Delta$PPL & SSD core & E2E \\
\midrule
130M & 82.1\% & $+0.75\%$ & $2.01\times$ & $1.22\times$ \\
370M & 82.3\% & $+0.46\%$ & $2.05\times$ & $1.18\times$ \\
780M & 82.0\% & $+0.12\%$ & $2.05\times$ & $1.13\times$ \\
1.3B & 83.2\% & $+0.12\%$ & $2.02\times$ & $1.13\times$ \\
2.7B & 81.3\% & $+0.12\%$ & $1.97\times$ & $1.10\times$ \\
8B   & 79.5\% & $+0.19\%$ & $1.78\times$ & $1.06\times$ \\
\bottomrule
\end{tabular}
\end{table}

\textcolor{black}{Across the six models, SERESA achieves SSD-core speedups
of $1.78\times$--$2.05\times$ and end-to-end prefill speedups of
$1.06\times$--$1.22\times$. The relative increase in WikiText-2 perplexity
is at most $0.75\%$. On Mamba2-2.7B, SERESA alone achieves a
$1.97\times$ SSD-core speedup and a $1.10\times$ end-to-end prefill
speedup.}

\paragraph{\textcolor{black}{SERESA Performance on NVIDIA H100 and Blackwell.}}

\textcolor{black}{We evaluate SERESA across six Mamba-2 models (130M--8B) on the NVIDIA H100 SXM 80GB and the NVIDIA RTX PRO 6000 Blackwell Max-Q Workstation Edition.
The Blackwell runs use SERESA's \texttt{strict} setting.
Table~\ref{tab:h100_blackwell} reports the local-head ratio, relative
perplexity change, SSD-core speedup, and end-to-end prefill speedup
for each model.}

\begin{table}[htbp]
\centering
\caption{%
\textcolor{black}{SERESA performance on NVIDIA H100 and Blackwell.
Local-head ratios and relative perplexity changes ($\Delta$PPL) are listed
in H100 / Blackwell order. Speedups and $\Delta$PPL are measured relative
to the corresponding full-recurrence baseline for each model and GPU.
E2E denotes end-to-end prefill.}
}
\label{tab:h100_blackwell}
\small
\setlength{\tabcolsep}{4pt}
\begin{tabular}{lcccccc}
\toprule
& & & \multicolumn{2}{c}{H100} & \multicolumn{2}{c}{Blackwell} \\
\cmidrule(lr){4-5}\cmidrule(lr){6-7}
Model & Local-head ratio & $\Delta$PPL
& SSD core & E2E & SSD core & E2E \\
\midrule
130M & 82.1\% & $+0.77\%$
     & $1.74\times$ & $1.24\times$ & $1.75\times$ & $1.189\times$ \\
370M & 82.3\% & $+0.48\%$
     & $1.87\times$ & $1.23\times$ & $1.86\times$ & $1.163\times$ \\
780M & 82.0\% & $+0.15\%$
     & $1.75\times$ & $1.19\times$ & $1.82\times$ & $1.115\times$ \\
1.3B & 83.2\% & $+0.10\%$
     & $1.58\times$ & $1.15\times$ & $1.83\times$ & $1.095\times$ \\
2.7B & 81.3\% & $+0.25\%$
     & $1.92\times$ & $1.17\times$ & $1.83\times$ & $1.071\times$ \\
8B   & 79.5\% & $+0.43\%$
     & $1.89\times$ & $1.09\times$ & $1.81\times$ & $1.045\times$ \\
\bottomrule
\end{tabular}
\end{table}

\textcolor{black}{SERESA reduces end-to-end prefill latency for all six models on both
GPUs. SSD-core speedups range from $1.58\times$ to $1.92\times$ on H100
and from $1.75\times$ to $1.86\times$ on Blackwell. End-to-end prefill
speedups reach $1.24\times$ on H100 and $1.189\times$ on Blackwell, with
relative perplexity increases of at most $0.77\%$ across the evaluated
configurations.}

\clearpage

\section{Length-Restricted SSD Forward}
\label{app:restricted_ssd}

\begin{algorithm}[htbp]
\caption{\textcolor{black}{SERESA length-restricted SSD forward for one layer (per head).}}
\label{alg:seresa_ssd}
\begin{algorithmic}[1]
\Require SSD inputs $x_t, B_t, C_t, \Delta_t$ at positions $t=1,\dots,L$; decay parameter $A$;
         chunk size $Q$; recurrence length $R\le Q$; global/local head sets $\mathcal{H}_{\mathrm{g}},\mathcal{H}_{\mathrm{l}}$
\Ensure SSD output $y_t$
\State Contribution of input $s$ to output $t$ ($s\le t$):
       $\;K(t,s) = (C_t^{\top}B_s)\,\exp\!\big(\textstyle\sum_{k=s+1}^{t} A\Delta_k\big)\,\Delta_s$
\If{$h\in\mathcal{H}_{\mathrm{g}}$} \Comment{global head}
  \State $y_t \gets \sum_{s\le t} K(t,s)\,x_s$ \Comment{standard chunked SSD with inter-chunk state passing}
\Else \Comment{local head: only the last $R$ inputs}
  \For{each position $t$, with $t_0$ the start of its chunk}
    \State $y_t \gets \sum_{s=\max(t_0,\,t-R+1)}^{t} K(t,s)\,x_s$
           \Comment{restricted intra-chunk}
    \If{$t-R+1 < t_0$} \Comment{window crosses the chunk boundary}
      \State $y_t \gets y_t + \sum_{s=t-R+1}^{t_0-1} K(t,s)\,x_s$
             \Comment{boundary correction}
    \EndIf
  \EndFor
\EndIf
\end{algorithmic}
\end{algorithm}



\textcolor{black}{Algorithm 2 presents the forward computation of SERESA for each head in a single SSD layer. The coefficient $K(t,s)$ determines the contribution of input $x_s$ to the output at position $t$. It is the product of the interaction $C_t^{\top}B_s$, the cumulative decay from $s$ to $t$, and the step size $\Delta_s$ at the input position. The standard SSD output sums these contributions over all positions up to and including $t$, yielding $\sum_{s\le t}K(t,s)x_s$.}

\textcolor{black}{Global heads evaluate the full sum using the standard SSD computation. The sequence is partitioned into chunks of length $Q$. Contributions within each chunk are computed directly, while contributions from earlier chunks are incorporated by computing a state for each chunk and passing it to the next.}

\textcolor{black}{Local heads sum only the $R$ most recent inputs, corresponding to lags smaller than $R$, and omit chunk-state computation and propagation. The sum is evaluated in two stages. First, the restricted intra-chunk stage sums contributions from positions $\max(t_0,\,t-R+1)\le s\le t$, where $t_0$ is the starting position of the chunk containing $t$. Second, if the window extends into the preceding chunk ($t-R+1<t_0$), the boundary correction adds the remaining contributions from positions $t-R+1\le s<t_0$. Together, the two stages yield exactly the truncated sum $\sum_{s=t-R+1}^{t}K(t,s)x_s$, with the lower bound clipped to the start of the sequence when necessary. Since $R\le Q$, boundary correction is needed only for the first $R-1$ positions of a chunk with a predecessor and uses only the final $R-1$ positions of the immediately preceding chunk.}

\clearpage

\section{Extended Discussion on Head-Selection Criteria}
\label{app:head_selection}

\textcolor{black}{This section defines the head-selection criteria compared in Figure~\ref{fig:ablation}(a) and describes their evaluation settings.}

\begin{table}[htbp]
\centering
\small
\caption{\textcolor{black}{Information used by each head-selection criterion and whether it requires training.}}
\label{tab:criteria_summary}
\begin{tabular}{lcccc}
\toprule
Criterion & Decay & $B$, $C$, $X$ & Temporal-lag distribution & Training \\
\midrule
SERESA (Coverage) & \checkmark & \checkmark & \checkmark & -- \\
Cum-decay & \checkmark & -- & -- & -- \\
Learning-based & \multicolumn{3}{c}{Mixture of full and restricted outputs} & \checkmark \\
$y$-magnitude & \multicolumn{3}{c}{Head-output magnitude} & -- \\
Random & -- & -- & -- & -- \\
\bottomrule
\end{tabular}
\end{table}

\paragraph{\textcolor{black}{Common Settings.}}
\textcolor{black}{We evaluated all criteria on Mamba2-2.7B, which has 64 layers and 80 heads per layer, for a total of 5,120 heads.
We fixed the local-head budget at SERESA's ERL-derived value of $K=4{,}160$ (81.25\%).
For each criterion, we computed a score for every head, ranked the heads jointly across all layers, and designated the $K$ highest-priority heads as local.
During evaluation, all criteria used $R=64$ for local heads, exact boundary correction, and a chunk size of 256.
We measured perplexity following the evaluation protocol in Appendix~\ref{app:latency_setup}.}


\paragraph{\textcolor{black}{Cum-decay (Input-dependent Cumulative Decay).}}
\textcolor{black}{LongMamba~\citep{ye2025longmamba} compares the cumulative decay factor over the training sequence length $L$,
$\prod_{t=1}^{L}\bar{A}_t=\exp\!\left(A\sum_{t=1}^{L}\Delta_t\right)$,
with an empirical threshold $\theta$ to classify hidden-state channels as global or local.
It applies token filtering to global channels on longer inputs.
We adapted this cumulative decay measure to head selection in Mamba-2.
Using the same five calibration sequences as Coverage, we computed
$\Delta t_{h,t}=\operatorname{softplus}(\Delta t^{\mathrm{raw}}_{h,t}+b_h)$.
For each sequence, we computed the cumulative log-decay
$A_h\sum_{t=1}^{2048}\Delta t_{h,t}$ over the full training sequence length of 2,048 tokens.
We averaged these values across the five sequences to obtain a score for each head and selected the $K$ heads with the lowest scores, corresponding to the strongest decay, as local.
The mean Spearman correlation between head rankings across sequences was 0.98.
The criterion uses input-dependent step sizes to compute cumulative decay. It omits $B$, $C$, and $X$ as direct factors in recurrent contributions and does not compute a lag-wise contribution distribution.}

\paragraph{\textcolor{black}{Learning-based Selection.}}
\textcolor{black}{DuoAttention~\citep{xiao2025duoattention} uses a per-head gate $\alpha_h$ to mix the outputs of full attention and streaming attention.
Streaming attention uses attention sinks and recent tokens.
DuoAttention trains the gates with a distillation loss and $\ell_1$ regularization, then thresholds the learned gates to partition heads into retrieval and streaming heads.
We adapted this gating scheme to SSD by mixing each head's outputs as
$y_h=\alpha_h\,y_h^{\mathrm{full}}+(1-\alpha_h)\,y_h^{\mathrm{restricted}}$.
During training, $y_h^{\mathrm{restricted}}$ includes only recurrent contributions within the same chunk at lags shorter than $R=64$.
The training objective combines next-token cross-entropy on Pile text with gate regularization,
$\mathcal{L}=\mathcal{L}_{\mathrm{CE}}+0.02\lVert\boldsymbol{\alpha}\rVert_1$,
where $\lVert\cdot\rVert_1$ denotes the mean absolute gate value across heads.
We used randomly cropped 1,024-token spans from 400 Pile validation documents and trained for 300 steps with a gradient accumulation factor of 4, resuming from the step-150 checkpoint.
We decayed the learning rate from 0.08 to 0.005 using a cosine schedule and set the gradient clipping threshold to 1.0.
We froze the model weights, initialized each $\alpha_h$ to 1, and clipped the gates to $[0,1]$ after each step.
After training, we designated the $K$ heads with the smallest $\alpha_h$ values as local and applied exact boundary correction during evaluation under the common settings.}

\paragraph{\textcolor{black}{$y$-magnitude.}}
\textcolor{black}{We ran a single dense forward pass on one 2,048-token calibration sequence and recorded each head's output $y_h$ after gated RMSNorm and before the output projection.
We scored each head by its mean absolute output, $\operatorname{mean}|y_h|$, and selected the $K$ heads with the lowest scores as local.
This criterion evaluates head selection based solely on output magnitude.}

\clearpage

\section{LLM Usage Statement}

We used OpenAI's ChatGPT (GPT-5; \url{https://chatgpt.com/})~\citep{openai2025gpt5} and Anthropic's Claude (\url{https://claude.ai/})~\citep{anthropic2026claude} to polish the writing of the manuscript, improving its clarity and readability. All LLM-assisted revisions were based on author-provided research content and were reviewed and verified by the authors. The research ideas, experimental results, and final scientific claims were determined by the authors, who take full responsibility for the content of this paper.

\end{document}